\documentclass[11pt,a4paper]{article}
\usepackage[margin=25mm]{geometry}
\usepackage[T1]{fontenc}
\usepackage{lmodern,microtype}
\usepackage{amsmath,amssymb,amsthm,bm}
\newtheorem{proposition}{Proposition}
\usepackage{graphicx,booktabs,array}
\usepackage{xcolor,caption}
\usepackage[colorlinks=true,linkcolor=blue!50!black,citecolor=blue!50!black,urlcolor=blue!50!black]{hyperref}
\usepackage{fancyhdr}
\graphicspath{{figures/}}
\newcommand{\E}{\mathbb E}
\newcommand{\A}{A}
\newcommand{\OAL}{\mathcal O}
\title{\textbf{Attention Dynamics and Context Spectroscopy Theory}\\ \textbf{for Dataset Characterization with Specialized LLM Probes}}

\author{Fu Li\\{\small Oracle}\\{\small\texttt{fu.li@oracle.com}}}
\date{5 December 2026\\[3pt]\small Revised extended preprint}
\hypersetup{pdftitle={Attention Dynamics and Context Spectroscopy Theory for Dataset Characterization with Specialized LLM Probes},pdfauthor={Fu Li}}
\begin{document}
\maketitle
\thispagestyle{fancy}
\begin{abstract}

We develop Attention Dynamics and Context Spectroscopy (ADCS), a quantitative theoretical framework that establishes contextual relationships among discrete tokens through attention dynamics and represents their evolution in a continuous frequency domain. Using complementary statistical and neural probes, we demonstrate that dataset characteristics can be quantitatively identified through their projections into probe-specific spectral response spaces. This formulation establishes a foundation for interpreting contextual information processing in large language models. We treat attention trajectories as the dynamical objects and construct normalized context line shapes from their accumulated phase response. The theory establishes continuity, order sensitivity, contraction, spectral overlap, mixture geometry, and multi-probe fingerprints. As a first application, four instruments (Bayesian, Pythia, SmolLM2, and SmolVLM) characterize 41 controlled conditions through 164 group spectra. The statistical reference distinguishes context count from statistical separation. On matched records, the probes reveal different spectral relationships among the same groups; controlled contrasts resolve statistical, textual, and visual characteristics. The measurements generalize dataset analysis from nominal diversity to complementary spectral maps. This foundation motivates context-focused LLM training, characteristic model fingerprints, and expert-resolved spectroscopy.

\end{abstract}
\noindent\textbf{Keywords:} contextual information dynamics; attention trajectories; context spectroscopy; dataset characterization; spectral fingerprints; observable-aligned learning.

\section{Introduction}
How does a language model organize contextual information as it processes successive tokens? Attention weights describe model-dependent relationships between queries and keys, and their ordered evolution defines an attention trajectory. A quantitative theory of these trajectories provides a way to examine contextual information dynamics.

We develop Attention Dynamics and Context Spectroscopy (ADCS), a quantitative theoretical framework that establishes contextual relationships among discrete tokens through attention dynamics and represents their evolution in a continuous frequency domain. Using complementary statistical and neural probes, we demonstrate that dataset characteristics can be quantitatively identified through their projections into probe-specific spectral response spaces. This formulation establishes a foundation for interpreting contextual information processing in large language models.

ADCS builds on Observable-Aligned Learning (OAL) \cite{oal} and stochastic line-shape theory \cite{kubo,blume}. The analogy with infrared and Raman spectroscopy is that complementary instruments resolve different characteristics of the same system. Here attention dynamics supplies the mathematical foundation, the phase-response line shape supplies the frequency-domain analysis, and a statistical or frozen neural probe supplies the measurement instrument. The token index is an ordered computational coordinate, not physical time. The spectrum has a continuous frequency coordinate even though the underlying tokens are discrete.

The object of ADCS differs from the model susceptibility to distributional perturbations studied by neural susceptibility spectroscopy \cite{gordon} and the frequency-domain attention-head parameters studied by frequency kernels \cite{han}. Our spectra characterize a specified observable of the ordered attention response to contextual records. They complement similarity-based data measurements \cite{diversity,vendi,wang,yang}. The central construction is
\[
 \text{Context record}\ \longrightarrow\
 \text{Attention trajectory}\ \longrightarrow\
 \text{Phase response}\ \longrightarrow\
 \text{Context spectrum}.
\]
A spectrum provides quantitative information about a selected dynamical observable; a family of spectra from complementary probes provides the corresponding information characteristics. This measurement map depends jointly on the model, the observable, and the contextual data.

Dataset characterization is the first application demonstrated here. The controlled \emph{Facts in Stats} testbed \cite{facts} supplies statistical and positional variations and a nominal exposure count. We use its generator to establish a statistical reference, then measure the same reconstructed records with complementary statistical and neural probes. The four-instrument study spans 41 controlled conditions, including all 27 FactStat structure--count combinations, a fixed-count separation sweep, and two crossed text--image panels.

The paper first develops the general attention-dynamics and spectral construction, then establishes the quantitative geometry of the measured responses. The experiments demonstrate how this geometry generalizes nominal dataset diversity. The outlook develops the corresponding research directions for efficient LLM training, model spectral fingerprints, and expert specialization. Supporting proofs, calibration experiments, full measurement protocols, and numerical results are collected in the appendices.

\section{Attention dynamics and context spectroscopy}
\label{sec:theory}
\subsection{Relational attention dynamics}
Let $D$ be a probability law over records $r$, where a record contains text, an image--text pair, or a statistical context. Define a probe $\Pi=(\theta,\mathcal O,\mathcal C,\alpha,\gamma)$, comprising frozen parameters $\theta$, observable $\mathcal O$, preprocessing and causal readout protocol $\mathcal C$, frequency scale $\alpha$, and resolution parameter $\gamma$. Each record yields a length-$T$ signal
\begin{equation}
 x_t(r)=\mathcal O[A_\theta(t;\mathcal C(r))],
 \quad t=0,\ldots,T-1.
 \label{eq:observable}
\end{equation}
$A_\theta$ denotes causal attention tensors or a specified statistical analogue. A teacher-forced masked forward pass measures the ordered contextual response along the causal token coordinate, with each query attending only to permitted keys at or before its position. This coordinate indexes information dynamics within a record, separately from training iteration.

For head $h$ in layer $\ell$, the causal attention weight $a_{\ell h}(t,j)$ quantifies a model-dependent directed relationship from query token $t$ to permitted key token $j$. Attention dynamics describe how these relationships evolve along the token coordinate. A scalar observable captures a selected aspect of this relational structure. For a permitted fixed-size key set $J_t$ define
\begin{align}
 m_{\ell h}(t;J_t)&=\sum_{j\in J_t}a_{\ell h}(t,j),\\
 \widetilde a_{\ell h}(t,j;J_t)&=a_{\ell h}(t,j)/m_{\ell h}(t;J_t).
 \label{eq:mass}
\end{align}
Assume positive mass on $J_t$. A local text-concentration observable is the mean inverse participation ratio (IPR) over $L$ layers and $H$ heads:
\begin{equation}
 x_t^{\rm text}=\frac{1}{LH}\sum_{\ell,h}
 \sum_{j\in J_t}\widetilde a_{\ell h}(t,j;J_t)^2 .
 \label{eq:local}
\end{equation}
$J_t$ contains the most recent $W$ keys including the query; $1/W\le x_t^{\rm text}\le1$. Fixed support and renormalization provide a comparable concentration coordinate across query positions, while retaining context- and model-dependent responses.

For a vision-language model, let $J_{\rm im}$ contain the $K$ keys of one image. We distinguish total image-directed attention mass and concentration conditional on that mass:
\begin{align}
 x_t^{\rm mass}&=\frac{1}{LH}\sum_{\ell,h}m_{\ell h}(t;J_{\rm im}),\\
 x_t^{\rm im}&=\frac{1}{LH}\sum_{\ell,h}
 \frac{\sum_{j\in J_{\rm im}}\widetilde a_{\ell h}(t,j;J_{\rm im})^2-1/K}
 {1-1/K}.
 \label{eq:visual}
\end{align}
Both lie in $[0,1]$ for $K>1$. These channels provide complementary measurements of image-directed relationships. Holding checkpoint, support, tokenization, readout and frequency mapping fixed enables meaningful comparisons within each instrument.

We use \emph{contextual information dynamics} to mean the ordered variation of the selected contextual relationships in an attention trajectory. Equation~\eqref{eq:observable} specifies the measured coordinate; attention mass and concentration are complementary observables. Shannon information measures retain their usual meanings when defined on probability laws. Training-checkpoint evolution is a separate coordinate.

\subsection{Phase accumulation and finite-record response}
Map the scalar observable into an instantaneous information frequency $\nu_t=\alpha x_t$. Define a unit-modulus process over $T+1$ points:
\begin{equation}
 z_0=1,\quad z_{t+1}=z_t e^{-i\alpha x_t},
 \quad z_t=e^{-i\alpha\sum_{s<t}x_s}.
 \label{eq:phase}
\end{equation}
For a stationary trajectory, the corresponding ensemble response is
\begin{equation}
 R_D(n)=\E_D\exp\left[-i\alpha\sum_{t=0}^{n-1}x_t\right].
 \label{eq:stationary}
\end{equation}
This characteristic function of accumulated attention contains higher-order joint information, in contrast to the two-point autocorrelation of $x_t$. Appendix~\ref{app:stat_reference} gives the stationary statistical construction.

To characterize finite, possibly nonstationary neural trajectories, we define the lag-weighted response of $z$:
\begin{equation}
 \widehat R_D(n)=\E_D\!\left[\frac{1}{T+1}
 \sum_{t=0}^{T-n}z_{t+n}z_t^*\right],\quad 0\le n\le T.
 \label{eq:finite}
\end{equation}
Set $\widehat R(-n)=\widehat R(n)^*$ and $\widehat R(n)=0$ beyond the record length. The divisor $T+1$ rather than $T+1-n$ makes the finite response positive definite; $\widehat R(0)=1$. Its damped Fourier series defines the context line shape
\begin{equation}
 \boxed{I_\Pi(\omega\mid D)=\frac{1}{2\pi}
 \sum_{n=-T}^{T}\widehat R_D(n)e^{-\gamma|n|}e^{i\omega n}.}
 \label{eq:line}
\end{equation}
Here $-\pi\le\omega<\pi$ is angular frequency in radians per token step. For an empirical dataset the expectation is the arithmetic average of record responses.

\begin{proposition}[Existence and normalization]
\label{prop:positive}
For any record law $D$ on finite records of common length $T$, and $\gamma\ge0$, Eq.~\eqref{eq:line} is nonnegative and integrates to one without stationarity or ergodicity.
\end{proposition}
\begin{proof}
At $\gamma=0$ the record contribution is
\begin{equation}
 k_0(r,\omega)=\frac{\left|\sum_{t=0}^{T}z_t(r)e^{i\omega t}\right|^2}
 {2\pi(T+1)} .
 \label{eq:periodogram}
\end{equation}
Expanding the square gives Eq.~\eqref{eq:finite}; orthogonality and $|z_t|=1$ give unit area. For $\gamma>0$, damping Fourier coefficients by $e^{-\gamma|n|}$ convolves $k_0$ on the circle with the normalized Poisson kernel
\begin{equation}
 p_\gamma(u)=\frac{1-e^{-2\gamma}}{2\pi(1+e^{-2\gamma}-2e^{-\gamma}\cos u)}.
 \label{eq:poisson}
\end{equation}
Convolution and record averaging preserve both properties.
\end{proof}
Equation~\eqref{eq:line} is a finite trigonometric polynomial: $I_\Pi(\omega\mid D)$ is a real-analytic, $2\pi$-periodic function of continuous frequency. This provides a continuous spectral representation of a discrete attention trajectory. The FFT samples the line shape, and the measurement is generally many-to-one.

A constant $x_t=x_0$ gives a finite line centered at $\alpha x_0$ modulo $2\pi$. The record length and damping define instrumental linewidth and resolution; zero padding refines the sampling grid. Each instrument defines its own frequency calibration.

\subsection{Order sensitivity beyond static statistics}
\begin{proposition}[Same histogram, different line shapes]
\label{prop:order}
For $\alpha\not\equiv0\pmod{2\pi}$, there exist records with identical scalar multisets but distinct spectra at every finite $\gamma\ge0$.
\end{proposition}
\begin{proof}
Take $T=4$, $x=(0,1,0,1)$ and $y=(0,0,1,1)$. Their first-lag responses coincide, but their second-lag responses are $3e^{-i\alpha}/5$ and $(1+e^{-i\alpha}+e^{-2i\alpha})/5$. The difference is $2e^{-i\alpha}(1-\cos\alpha)/5$, nonzero by hypothesis. Damping multiplies it by a positive factor, so uniqueness of Fourier coefficients proves the claim.
\end{proof}
The example establishes information beyond any permutation-invariant statistic of the scalar values. The representation has a precise symmetry: record reversal preserves contiguous lag-sum multisets and therefore its spectrum. The frequency coordinate in Eq.~\eqref{eq:line} is also distinct from the fluctuation frequency in a connected covariance PSD.

\section{Quantitative spectral characterization}
\label{sec:metrics}
For a fixed instrument $\Pi$, let $I_g=I_\Pi(\cdot\mid D_g)$. The peak frequency and full width at half maximum (FWHM) characterize the line shape. We use the connected half-maximum region of its global maximum. Spectra with several peaks are also compared through their full shapes.

For unit-area, nonnegative spectra, define the Bhattacharyya affinity and common spectral area
\begin{align}
 A_{gh}&=\int_{-\pi}^{\pi}\sqrt{I_g(\omega)I_h(\omega)}\,d\omega,\\
 B_{gh}&=\int_{-\pi}^{\pi}\min\{I_g(\omega),I_h(\omega)\}\,d\omega .
 \label{eq:overlap}
\end{align}

Both measures lie in $[0,1]$ and equal one when the spectra coincide almost everywhere. The squared Hellinger distance is $H^2(I_g,I_h)=1-A_{gh}$. Its square root is a metric on normalized spectra and a pseudometric on data laws under a fixed probe.

\begin{proposition}[Contraction under a fixed probe]
\label{prop:contract}
For record laws $P,Q$ processed by the same $\Pi$,
\begin{equation}
 H^2(I_\Pi(\cdot\mid P),I_\Pi(\cdot\mid Q))\le H^2(P,Q).
 \label{eq:contract}
\end{equation}
\end{proposition}
\begin{proof}
The broadened record spectrum $k(r,\omega)$ is a Markov kernel by Proposition~\ref{prop:positive}. With densities $p,q$ relative to a common dominating measure, Cauchy--Schwarz at each $\omega$ gives
$\sqrt{(\int kp)(\int kq)}\ge\int k\sqrt{pq}$.
Integration in $\omega$ proves the affinity inequality.
\end{proof}
The contraction law provides a quantitative measurement boundary. A text-only probe is invariant when only unobserved images change; a complementary vision channel is therefore appropriate. Additional broadening is another Markov kernel and cannot increase Hellinger separation.

For fixed $\Pi$, the finite-record spectrum is a linear functional of the record law: for $D_{\boldsymbol w}=\sum_iw_iD_i$ with nonnegative weights summing to one,
\begin{equation}
 I_\Pi(\omega\mid D_{\boldsymbol w})=\sum_iw_i I_\Pi(\omega\mid D_i).
 \label{eq:finite_mix}
\end{equation}

The stationary mixture formula in Eq.~\eqref{eq:mixture} has the same linearity. Group conditioning is retained as part of the probe. Thus source weights can be compared using the measured group spectra; changing the observable or refitting the reference requires a new measurement. Representativeness is measured by affinity to $I_{\rm tot}=\sum_gw_gI_g$ or to the leave-one-out reference $I_{-g}=(I_{\rm tot}-w_gI_g)/(1-w_g)$ for $w_g<1$.

A similarity-sensitive effective number of groups follows by treating $\sqrt{I_g}$ as a normalized element of $L^2[-\pi,\pi]$:
\begin{align}
 \rho&=\sum_g w_g|\sqrt{I_g}\rangle\langle\sqrt{I_g}|,\\
 D_{\rm ADCS}&=\frac{1}{\operatorname{Tr}(\rho^2)}
 =\left[\sum_{g,h}w_gw_h A_{gh}^2\right]^{-1}.
 \label{eq:deff}
\end{align}
This classical construction satisfies $1\leq D_{\rm ADCS}\leq1/\sum_gw_g^2$. Identical spectra yield one effective group; mutually disjoint spectra attain the upper bound. It is related to similarity-sensitive effective-number diversity \cite{diversity}. This defines a similarity-sensitive count of distinguishable spectral groups in the selected response space. Semantic or learning relevance depends on alignment of the measurement observable.

\paragraph{Probe-specific response spaces.}
For a specified instrument $\Pi_p=(\theta_p,\mathcal O_p,\mathcal C_p,\alpha_p,\gamma_p)$, denote the measured spectrum by $I_p(\omega\mid D)$. The map from a data law to this response is a measurement projection in the operational sense: it preserves the selected information coordinates, not necessarily every feature of a dataset. It is not assumed to be an orthogonal or invertible projection. With $P$ instruments, define the spectral fingerprint and the weighted product-space distance
\begin{align}
 \mathcal I(D)&=\bigl(I_1(\cdot\mid D),\ldots,I_P(\cdot\mid D)\bigr),\label{eq:fingerprint}\\
 d_{\rm ADCS}^2(D_i,D_j)&=\sum_{p=1}^P v_p\bigl(1-A_{ij}^{(p)}\bigr),
 \quad v_p>0,\quad \sum_p v_p=1. \label{eq:adcs_distance}
\end{align}
Indeed, this is half the squared norm of the difference of the weighted square-root spectra in a direct sum of $L^2$ spaces. The distance is a metric on the product of measured spectra and a pseudometric on data laws. Instrument weights specify the comparison and need not be learned; we use $v_p=1/4$ for four-probe experiments. The comparison does not align or equate absolute frequencies between different instruments.

\paragraph{Probe-dependent information characteristics.}
The spectral fingerprint provides two levels of characterization: individual line shapes describe selected contextual responses, while pairwise spectral distances describe relationships among those responses. In a fixed response space, exact equality of measured spectra defines an equivalence relation
\[
 D_i\sim_p D_j
 \quad\Longleftrightarrow\quad
 I_p(\cdot\mid D_i)=I_p(\cdot\mid D_j)\quad\text{a.e.}
\]
Positive weights in Eq.~\eqref{eq:adcs_distance} imply that $d_{\rm ADCS}(D_i,D_j)=0$ precisely when $D_i\sim_p D_j$ for every measured probe. Combining instruments therefore refines (or preserves) the equivalence classes associated with any single instrument. In finite samples, small distances describe measured proximity at the specified resolution; their statistical interpretation follows from the sampling and calibration design. The spectral characteristics describe the dataset--probe interaction. Controlled changes of the input identify the information dimensions resolved by the instrument, such as statistical, textual, or visual variation.

\paragraph{A general information-dynamical measurement map.}
The construction can be viewed as a single response map of model parameters and contextual data laws. For a specified observable and measurement protocol, write
\[
 \mathfrak S_{\mathcal O,\mathcal C,\alpha,\gamma}:
 (\theta,D)\longmapsto
 I_{(\theta,\mathcal O,\mathcal C,\alpha,\gamma)}(\cdot\mid D).
\]
Here $\theta$ describes the statistical reference parameters when a Bayesian instrument is used. At fixed $\theta$, this map characterizes datasets through their measured attention trajectories. At fixed $D$, it characterizes model-dependent responses to a reference ensemble. The family of instruments in Eq.~\eqref{eq:fingerprint} generalizes the dataset map to multiple observable dimensions, with complementary probes refining the response equivalence classes. Model- and checkpoint-resolved measurements are therefore complementary restrictions of the same construction.

\section{Dataset characterization: statistical reference}
\label{sec:stat_calibration}
\subsection{Controlled context variations}

The source study \cite{facts} combines a statistical stream of generic tokens and an atomic factual stream. A fact is an ordered source--target token pair. Context templates consist of a generic-token Markov law and source/target positions. For each fact, a subset of templates is exposed in training; other templates for that fact form the out-of-distribution (OOD) test combinations. The authors' control is $\mathrm{DIV}=m/N$ with $N=10$ and $m=1,\ldots,9$. The reported main experiment uses 100 factual pairs, a generic vocabulary of three tokens, sequences of length 50 and a four-layer decoder-only autoregressive Transformer. The first half of a sequence is supplied as a prompt and the second half is generated autoregressively.

The three FactStat structures are MC1Pos10 (positional variation), MC10Pos1 (statistical variation), and MC10Pos10 (both). The published learning outcomes and model interventions characterize the consequences of contextual design. Here the generator supplies a controlled reference system for the ADCS measurements, rather than a spectral instrument. The separately trained frozen FactStat Transformer is an additional neural probe.

We first calibrate the statistical response. The Bayesian instrument uses posterior probabilities $a_{g,i}(t\mid f)$ over candidate context laws (Eq.~\eqref{eq:attention}) and their concentration $X_g(t)=\sum_i a_{g,i}^2$ (Eq.~\eqref{eq:focus}). For a uniform prior over $m$ labels, $m\E X_g-1$ equals the Pearson divergence between the joint label--history law and the product of its marginals (Eq.~\eqref{eq:chi}). This identifies the measured information characteristic as context-identification concentration.

We evaluate the stationary response exactly on the 729-state Markov window chain within each of 64 reconstructed generator pools, then average across pools. The six-generic-token window and fact-conditioned prior are fixed by the statistical measurement protocol. The numerical spectrum uses $\alpha=1$, $\gamma=.03$, 400 response steps and a 16,384-point Fourier grid. The 400-step stationary response is a model extension, not a neural rollout. Appendix~\ref{app:stat_protocol} gives the generator, numerical procedure, and full results.

\subsection{Count and statistical separation}

\begin{figure}[!htbp]
 \centering
 \includegraphics[width=.93\linewidth]{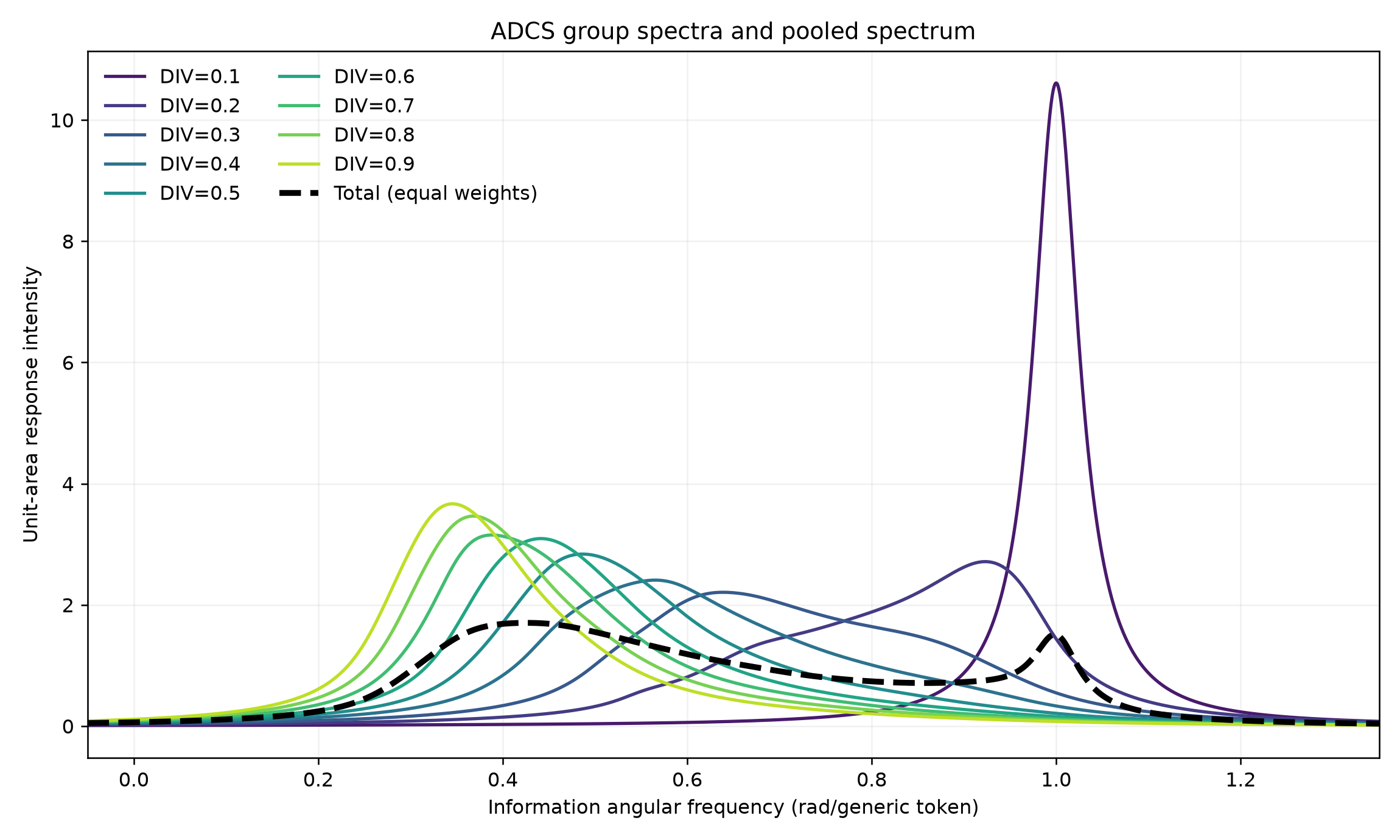}
 \caption{Group-resolved ADCS line shapes for all nine original nominal diversity values. The dashed curve is the equal-weight mixture of the group-conditioned spectra, not a measurement from a combined training corpus. All spectra have unit integrated area on $[-\pi,\pi)$. Curves are numerical Fourier transforms, not fitted Lorentzians.}
 \label{fig:all}
\end{figure}

Figure~\ref{fig:all} shows individual and pooled line shapes on the same absolute frequency coordinate. The spectral maxima shift toward lower frequencies with increasing $m$ in this reconstructed ensemble. The linewidth is nonmonotonic: the largest full width at half maximum (FWHM) occurs at DIV 0.3, followed by narrowing. The full spectral response thus reveals complementary changes in peak position, linewidth and intensity, rather than reducing diversity to a single monotonic coordinate. The pooled spectrum has two prominent maxima at approximately 0.425 and 0.999 rad per generic token. The upper-frequency maximum is influenced by the single-context reference-like contribution. These peaks quantify the characteristic response of the specified information-frequency map and resolution.

To separate statistical distinguishability from count, we also keep $m=5$ (DIV .5) fixed and interpolate the transition matrices between their arithmetic mean and the original matrices (Eq.~\eqref{eq:lambda}). The separation parameter $\lambda$ varies from zero to one. The five labels are retained when their laws coincide at $\lambda=0$.

\label{sec:fixeddiv}

\begin{figure}[!htbp]
 \centering
 \includegraphics[width=.94\linewidth]{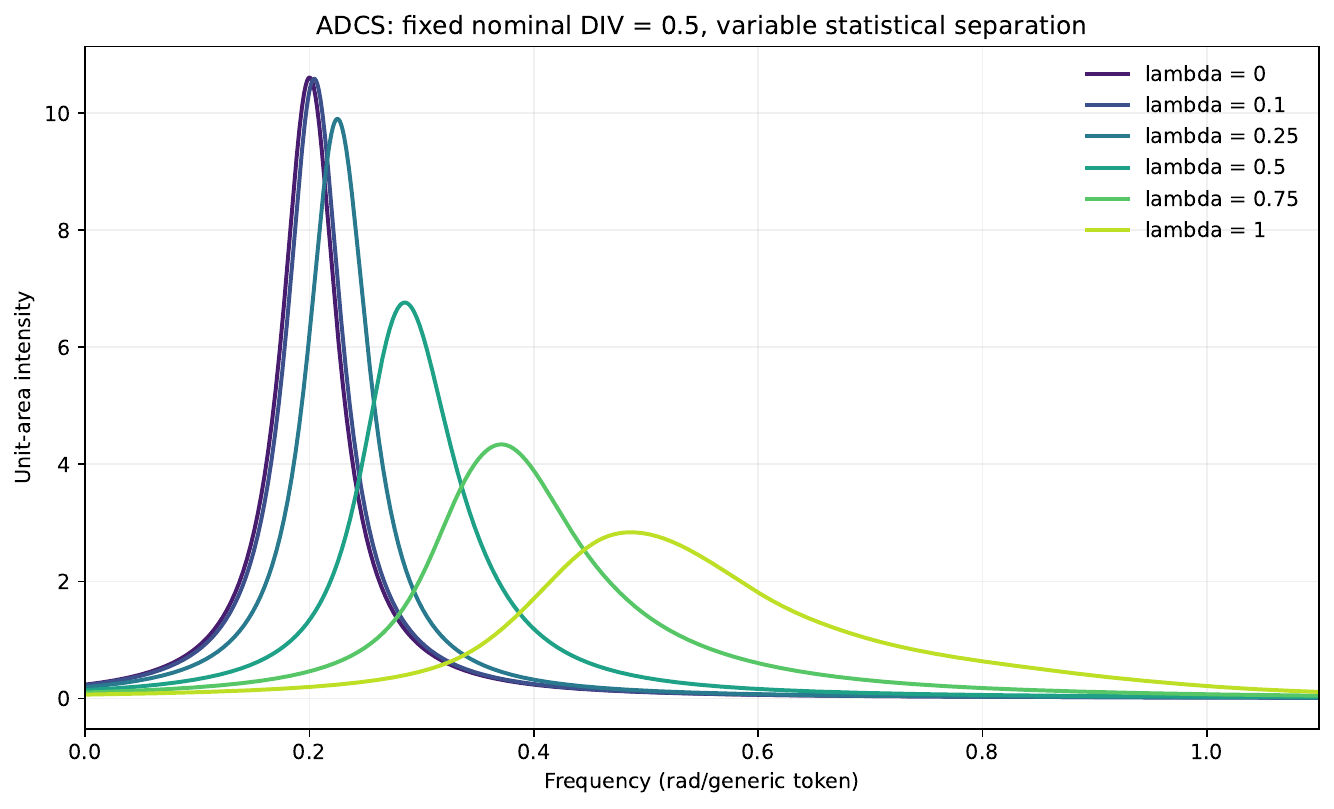}
 \caption{Context line shapes at fixed nominal DIV $=0.5$, with increasing statistical separation $\lambda$ of five Markov laws. All spectra use common frequency mapping, broadening and unit-area normalization. At $\lambda=0$ the five labels are statistically indistinguishable; at $\lambda=1$ the reconstructed original DIV 0.5 condition is recovered.}
 \label{fig:lambda}
\end{figure}

The separation experiment, Eq.~\eqref{eq:lambda}, is the principal controlled demonstration of discrimination beyond counts. Figure~\ref{fig:lambda} compares the line shapes on common frequency and intensity axes. At $\lambda=0$ the posterior is uniform over the five candidate labels and the line is resolution-broadened around $\alpha/m=0.2$. As statistical separation increases, posterior concentration increases and the line shifts toward higher frequencies and broadens. The peak moves from 0.2002 to 0.4867 rad per generic token, while FWHM increases from 0.0600 to 0.2540, a factor of 4.23. The affinity between the endpoint line shapes is 0.4704, despite their identical nominal DIV.

\begin{figure}[!htbp]
 \centering
 \includegraphics[width=.86\linewidth]{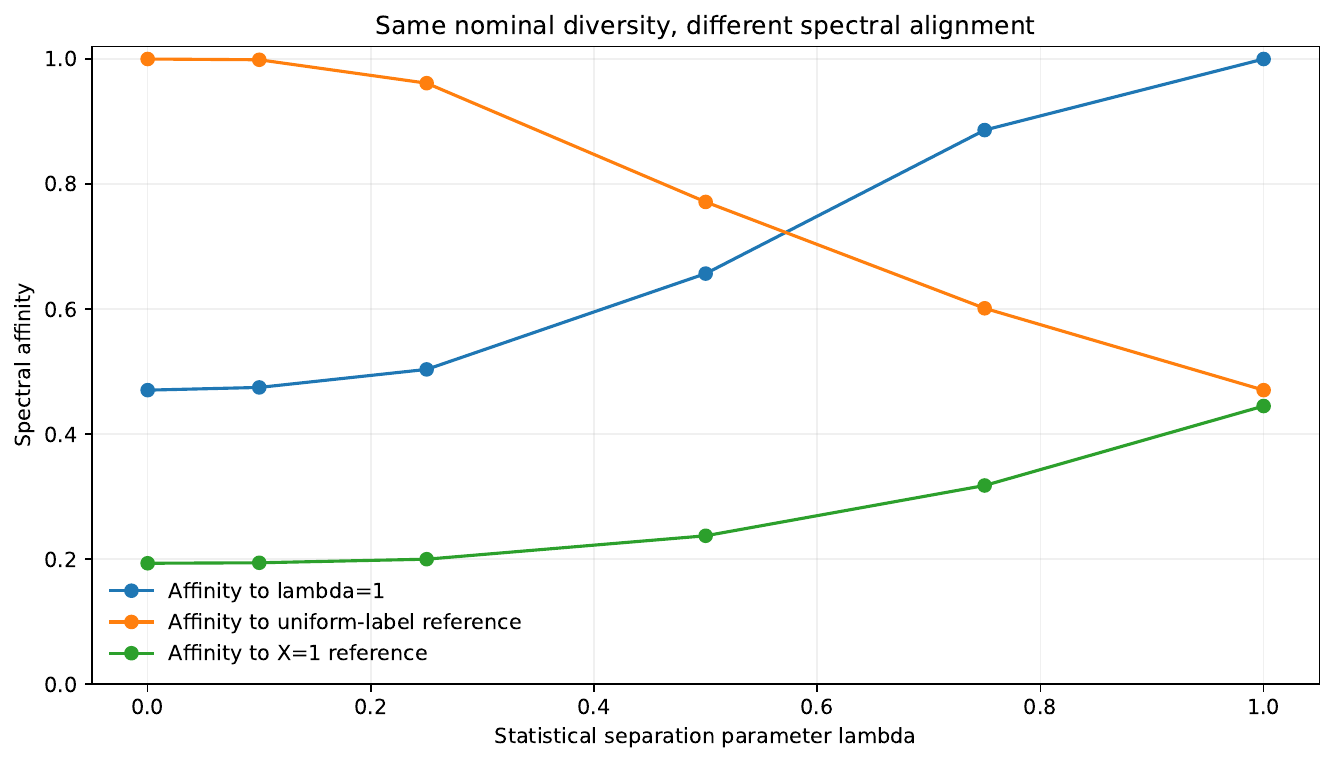}
 \caption{Frequency-domain affinities as the statistical laws separate at constant context count. Distinct reference line shapes answer distinct questions. Affinity to the uniform-label reference falls, whereas affinity to the fully separated context and to the ideal-concentration reference rises.}
 \label{fig:lambdaintersect}
\end{figure}

The opposite directions of peak shifts under the two controlled operations clarify the role of the line shape. Increasing $m$ distributes attention among more candidate laws and decreases mean concentration in our reconstructed ensemble. Increasing $\lambda$ at fixed $m$ makes the same modes more distinguishable and increases mean concentration. The opposite shifts resolve two distinct dimensions of contextual diversity in a common response space. The complete line shape and its overlaps complement peak and linewidth measurements; none alone identifies an arbitrary data-generating process. Transition-matrix spread and static concentration also distinguish the fixed-count conditions, providing reference measurements for evaluating the additional information supplied by spectroscopy.

\subsection{Representativeness and spectral redundancy}

The ideal-reference affinity decreases monotonically over the nine conditions (Table~\ref{tab:results}). In contrast, affinity to the pooled spectrum is nonmonotonic. The largest leave-one-group-out affinity is 0.9514 at DIV 0.5; DIV 0.4 and 0.6 have close values. The maximum occurs at 0.5 in 195 of 200 pool-bootstrap resamples, at 0.4 in four, and at 0.6 in one. This establishes the stability of the representativeness measurement conditional on the reconstructed generator and specified probe. The equal-weight total supplies a reference for this comparison; alternative mixture weights or learning-aligned targets define other representativeness objectives.

\begin{figure}[!htbp]
 \centering
 \includegraphics[width=.88\linewidth]{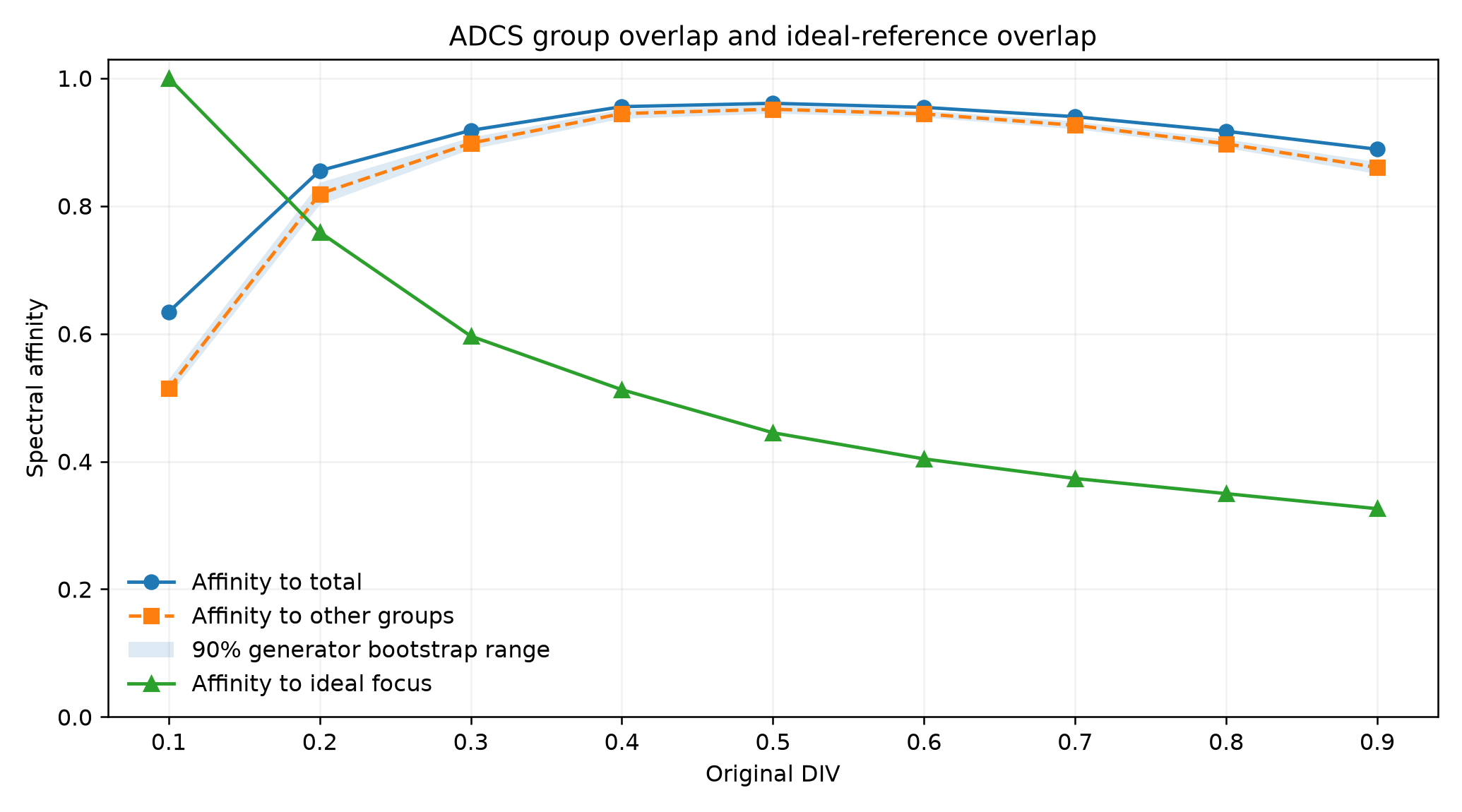}
 \caption{Affinity to the pooled group spectrum, leave-one-out affinity and affinity to the ideal-concentration reference. Shading is the generator-bootstrap range, not uncertainty over neural training runs.}
 \label{fig:overlap}
\end{figure}

These two controlled operations demonstrate why nominal DIV and statistical characteristics are distinct coordinates. The measured peaks, widths, and affinities describe the calibrated response, rather than a universal learning optimum. Appendix~\ref{app:stat_protocol} reports the complete spectral statistics (Tables~\ref{tab:results} and \ref{tab:lambda}).

\section{Dataset characterization: complementary probes}
\label{sec:adcs_study}
\subsection{Matched measurement design}
We measure 41 controlled conditions using four primary instruments: a Bayesian statistical reference, Pythia-70M-deduped \cite{pythia}, SmolLM2-360M \cite{smollm}, and SmolVLM-500M-Instruct \cite{smolvlm}. The three FactStat structures each contain nine DIV groups. Each group has 32 records from two reconstructed generator pools with matched fact identities. The fixed-count sweep has six groups of 32 records. Two crossed text--image panels have four cells and 16 or 32 records per cell (Table~\ref{tab:adcs_design}). These 1,248 record occurrences include shared earlier inputs and measurements.

The statistical reference uses a common bank of 30 structure--template labels per pool and a uniform prior across the 27 FactStat conditions. It observes causal prefix likelihoods but not the actual structure, DIV or exposure mask. The fixed-count sweep uses a fixed ten-law reference. In contrast to the fact-conditioned stationary calibration, these reference banks remain fixed across the corresponding conditions.

The three frozen neural models receive identical symbolic strings through a common injective single-token mapping. Their local attention IPR is measured over six recent keys and averaged over heads and layers. SmolVLM operates in language-only mode for these symbolic records. The additional frozen FactStat Transformer is a supporting reference. Every finite-record spectrum uses Eq.~\eqref{eq:line}, $\alpha=1$, $\gamma=.03$, and a 16,384-point Fourier grid. The study yields 164 group spectra and 24 equal-weight total spectra. Full protocols, model revisions and calibration banks appear in Appendix~\ref{sec:adcs_protocol}.

The designated 48 endpoint and modality tests use 1,999 paired swaps with Holm correction; the 12 exploratory cross-structure tests form a separate correction family. Inference is conditional on the matched records, fixed pools and exchangeability under the null. A direct phase-periodogram replay verifies the calculation of all group and total spectra, with maximum absolute numerical error $4.44\times10^{-15}$.

\begin{table}[!htbp]
\centering\small
\caption{Matched four-probe characterization. A record count denotes occurrences in conditions, not distinct natural-corpus samples; some inputs and previous measurements are deliberately reused.}
\label{tab:adcs_design}
\begin{tabular}{lrrr}
\toprule
Study & Conditions & Records/group & Occurrences\\
\midrule
MC1Pos10 & 9 & 32 & 288\\
MC10Pos1 & 9 & 32 & 288\\
MC10Pos10 & 9 & 32 & 288\\
Fixed-count & 6 & 32 & 192\\
Panel I & 4 & 16 & 64\\
Panel II & 4 & 32 & 128\\
\midrule
Total & 41 & -- & 1,248\\
\bottomrule
\end{tabular}
\end{table}

\subsection{Probe-dependent information characteristics}
\label{sec:probe_characteristics}
\begin{figure}[!htbp]
\centering
\includegraphics[width=.91\textwidth]{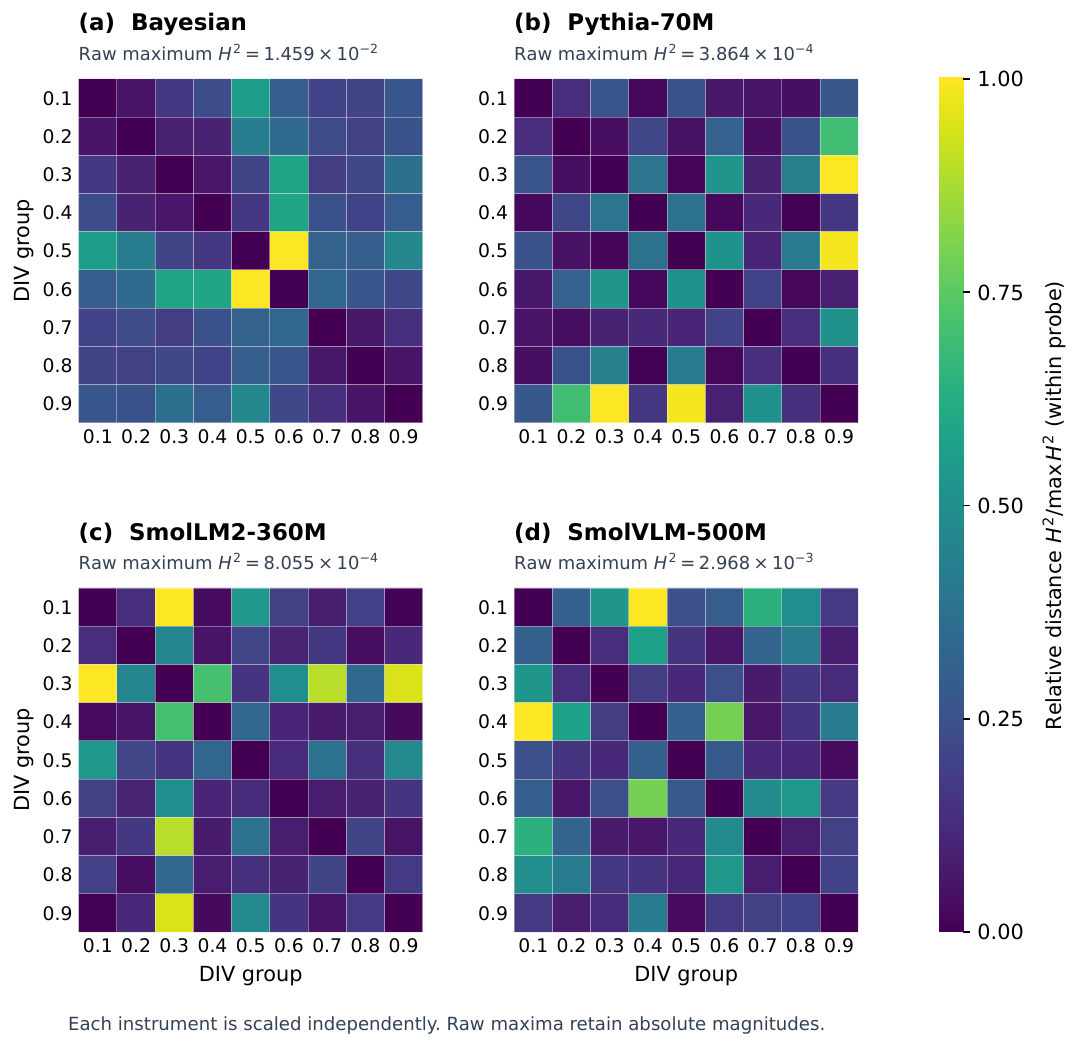}
\caption{Probe-specific spectral relationships among the nine statistical-only FactStat (MC10Pos1) DIV groups: (a) Bayesian, (b) Pythia-70M, (c) SmolLM2-360M and (d) SmolVLM-500M. Each panel displays $H^2_{ij}/\max_{k,l}H^2_{kl}$, with zero for coincident spectra and one for the largest measured distance. Raw maxima are reported above the panels. SmolVLM uses its language-only readout.}
\label{fig:div_four_probe}
\end{figure}

Figure~\ref{fig:div_four_probe} compares the spectral relationships among the nine statistical-only DIV groups. To emphasize each probe's characteristic geometry, we display

\begin{equation}
 \widetilde H_{ij}^{2,(p)}
 = \frac{1-A_{ij}^{(p)}}{s_p},\qquad
 s_p=\max_{k,l}(1-A_{kl}^{(p)})>0 .
 \label{eq:relative_display}
\end{equation}

This independent normalization is for visualization only. The raw maximum $s_p$ is reported above each panel; all quantitative distance statistics, affinities, effective counts and tests retain the original normalization.

The Bayesian panel describes posterior concentration over the context laws and position templates. The three neural panels describe the same local-attention observable evaluated by different frozen models. Thus they characterize distinct trajectories on identical inputs.

For Bayesian, Pythia, SmolLM2 and SmolVLM, the farthest DIV pairs are respectively .5/.6, .3/.9, .1/.3 and .1/.4. Their mean squared distances over the 36 distinct pairs are $.003974$, $.0000953$, $.000207$ and $.000838$. The raw distances quantify response separation, while the rescaled panels expose the characteristic patterns. Appendix~\ref{app:div_matrices} details each instrument and the positional and mixed context matrices.

An ordering reversal illustrates the generalization beyond a scalar DIV coordinate. The Bayesian distances for .1/.3 and .1/.9 are .002283 and .003890; SmolLM2 reverses this ordering, with $8.05\times10^{-4}$ and $6.12\times10^{-6}$. Positive scaling cannot create this reversal. These measured relationships therefore differ by more than a common sensitivity factor. The extrema and the reversal describe the measured matrices; the designated paired tests below provide inferential calibration.

\begin{figure}[!htbp]
 \centering
 \includegraphics[width=.73\linewidth]{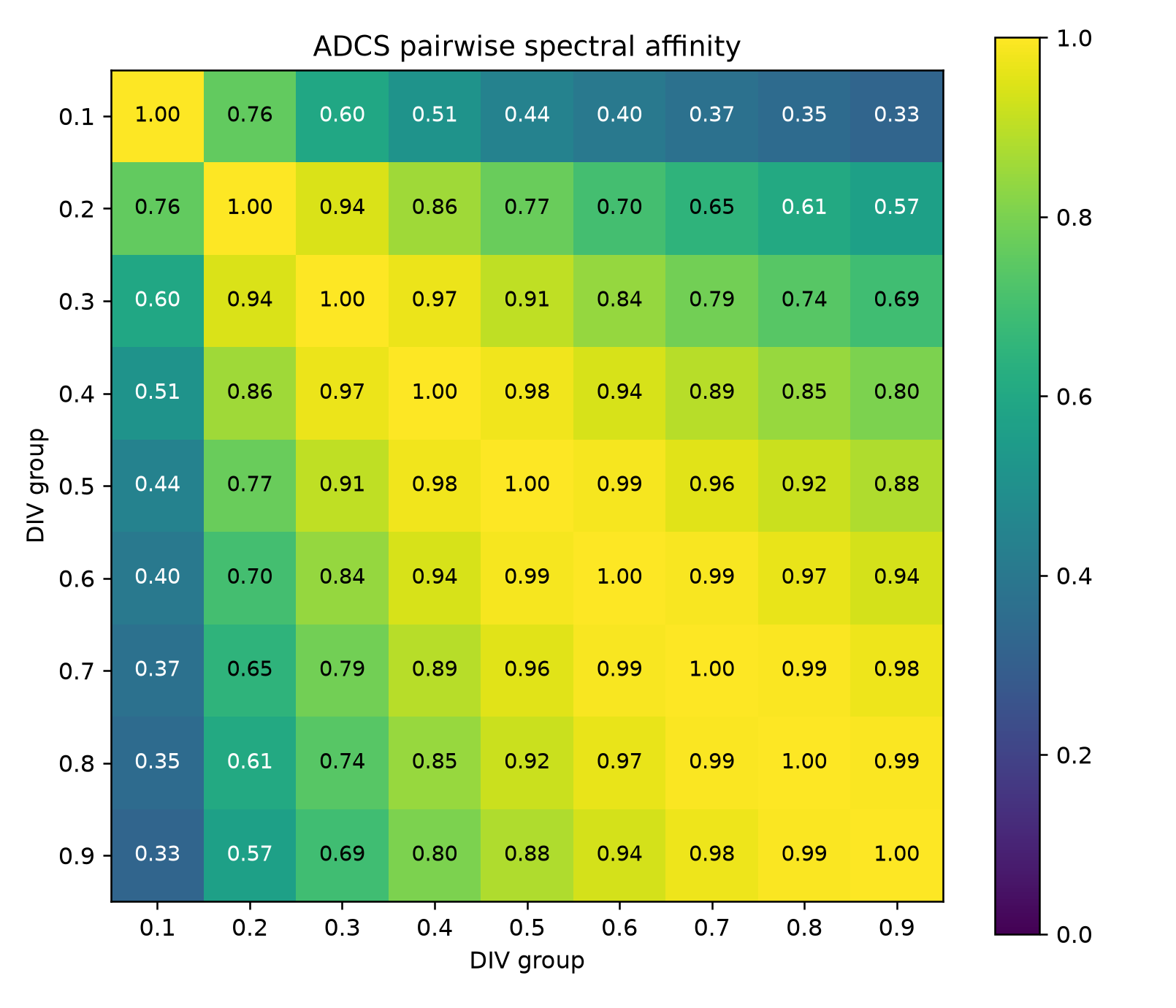}
 \caption{Stationary, fact-conditioned Bayesian calibration: pairwise spectral affinities of the nine DIV groups. High affinities indicate similar responses of the selected concentration observable. Unlike Fig.~\ref{fig:div_four_probe}, this panel displays affinity rather than relative distance.}
 \label{fig:matrix}
\end{figure}

The overlap matrix (Fig.~\ref{fig:matrix}) also compares groups without an external target. Affinity is approximately 0.326 between DIV 0.1 and 0.9, but 0.995 between DIV 0.8 and 0.9. The latter two groups are nearly redundant in this scalar response space. The effective number in Eq.~\eqref{eq:deff} equals 1.468 for the equal-weight mixture of nine groups, summarizing their substantial spectral overlap.

The common-prior Bayesian measurement in Fig.~\ref{fig:div_four_probe}(a) also identifies .8/.9 as its closest pair, with affinity .999172. This connects the finite-record and stationary statistical views while respecting their distinct priors and observation protocols. The neural probes extend the characterization to complementary attention trajectories. The shared FactStat reference system thus supports a family of quantitative, probe-specific contextual maps rather than a single universal diversity scale.

\subsection{Structural differences and fixed-count separation}

\begin{figure}[!htbp]
\centering
\includegraphics[width=.98\textwidth]{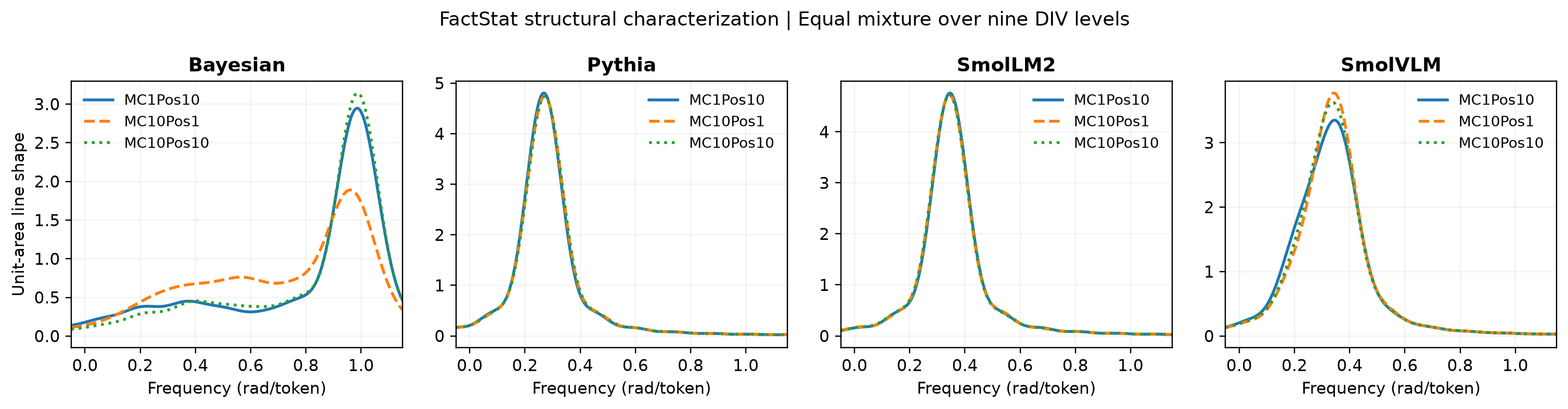}
\caption{Measured spectra of the three FactStat structures, averaged over the nine DIV levels within each structure. Each panel is one instrument with its own measurement coordinates. MC1Pos10: positional; MC10Pos1: statistical; MC10Pos10: mixed.}
\label{fig:adcs_structures}
\end{figure}

Figure~\ref{fig:adcs_structures} compares the three FactStat structures after averaging over their nine DIV groups, and Fig.~\ref{fig:adcs_27} gives the group-resolved geometry. Each column is a different instrument; the common Bayesian bank makes the comparison across structures within that statistical instrument well defined. The Bayesian spectra distinguish statistical-only contexts from positional-only and mixed contexts. Their squared Hellinger distances are .02445 and .02596, respectively (exploratory Holm-adjusted $p=.006$ for each), while positional versus mixed is closer (.00202). The same distinction between statistical-only and mixed is detected by Pythia and SmolLM2, with much smaller squared distances ($1.18\times10^{-5}$ and $3.66\times10^{-5}$; adjusted $p=.009$ and $.006$). These are complementary measurements of the constructed structures, not equality of their spectral geometries across probes. All three pairwise comparisons and both pool-specific estimates are archived. The equal-weight combined distances in Table~\ref{tab:adcs_structures} quantify these relationships in the product of the four response spaces. Because the Bayesian coordinate dominates several distances, we also retain every individual instrument matrix.

\begin{table}[!htbp]
\centering\small
\caption{Probe-specific squared Hellinger distances between the three FactStat structures, multiplied by $10^3$. Equal mixtures over nine DIV levels. The last column gives the equal-weight product-space distance $d_{\rm ADCS}$ (not multiplied by $10^3$). Asterisks denote exploratory Holm-adjusted $p<.05$ over 12 paired tests.}
\label{tab:adcs_structures}
\begin{tabular}{lrrrrr}
\toprule
Structure pair & Bayes & Pythia & SmolLM2 & SmolVLM & $d_{\rm ADCS}$\\
\midrule
Positional--statistical & 24.449$^{*}$ & 0.143 & 0.102 & 1.585 & 0.08105\\
Positional--mixed & 2.017 & 0.187 & 0.068 & 0.742 & 0.02745\\
Statistical--mixed & 25.963$^{*}$ & 0.012$^{*}$ & 0.037$^{*}$ & 0.306 & 0.08111\\
\bottomrule
\end{tabular}
\end{table}

Figure~\ref{fig:adcs_symbolic} shows all 33 symbolic conditions with each primary instrument. All four common instruments yield corrected nominal-DIV endpoint tests above the significance threshold. This result calibrates the measured distinction between information in the observed sequences and the hidden exposure assignment. The fact-conditioned reference incorporates the exposure information as a complementary measurement. This distinction is consistent with the fixed-prior invariance example in Appendix~\ref{app:identifiability}. The invariance property motivates the selection of complementary observables for the contextual characteristics of interest.

At fixed nominal count, the change in statistical separation is resolved by the common Bayesian bank and Pythia: $H^2=.028087$ and $.001362$, respectively, with Holm-adjusted $p=.024$ and $.043$. SmolLM2 and SmolVLM supply complementary line shapes under the same input protocol, with corrected endpoint tests above the significance threshold. Table~\ref{tab:adcs_endpoints} and Fig.~\ref{fig:adcs_endpoint} compare the full endpoint diagnostics. Effective spectral group counts are close to one for these particular scalar probes (Table~\ref{tab:adcs_effective}); thus high nominal count can coexist with closely overlapping measured spectra. Small distances quantify resemblance in the measured response space, while statistical tests calibrate the corresponding sampling variation. These results characterize the contextual differences accessible through the selected instruments.

\begin{table}[!htbp]
\centering\small
\caption{Symbolic endpoint distances, $10^3H^2$, under the four primary instruments. Nominal count compares DIV .1 and .9; fixed count compares separation $\lambda=0$ and 1. Asterisks indicate Holm-adjusted $p<.05$ across the 48 endpoint/modality tests.}
\label{tab:adcs_endpoints}
\begin{tabular}{lrrrr}
\toprule
Conditions & Bayes & Pythia & SmolLM2 & SmolVLM\\
\midrule
MC1Pos10 & 20.670 & 0.008 & 0.036 & 2.025\\
MC10Pos1 & 3.890 & 0.105 & 0.006 & 0.500\\
MC10Pos10 & 6.500 & 0.073 & 0.017 & 2.530\\
Fixed-count & 28.087$^{*}$ & 1.362$^{*}$ & 0.783 & 2.399\\
\bottomrule
\end{tabular}
\end{table}

\subsection{Complementary text and visual characteristics}
The two crossed panels vary text-topic and visual-pattern mixtures independently: A (low text/low image), B (high text/low image), C (low text/high image) and D (high text/high image). High mixtures contain four equally represented families. Text-only inputs are identical across A/C and B/D; images are identical across A/B and C/D. The visual patterns have matched palette and pixel counts but different spatial arrangement. The panels use different reference families and seeds while sharing the constructed family definitions.

The Bayesian instrument combines separately calibrated text and spatial-pattern spectra; SmolVLM combines its text IPR and conditional image IPR spectra. Each primary multimodal response is an equal mixture of the two normalized channel spectra. Pythia and SmolLM2 observe text only. The channel mixtures combine spectral measurements, rather than concatenating different observation coordinates.

\begin{figure}[!htbp]
\centering
\includegraphics[width=.98\textwidth]{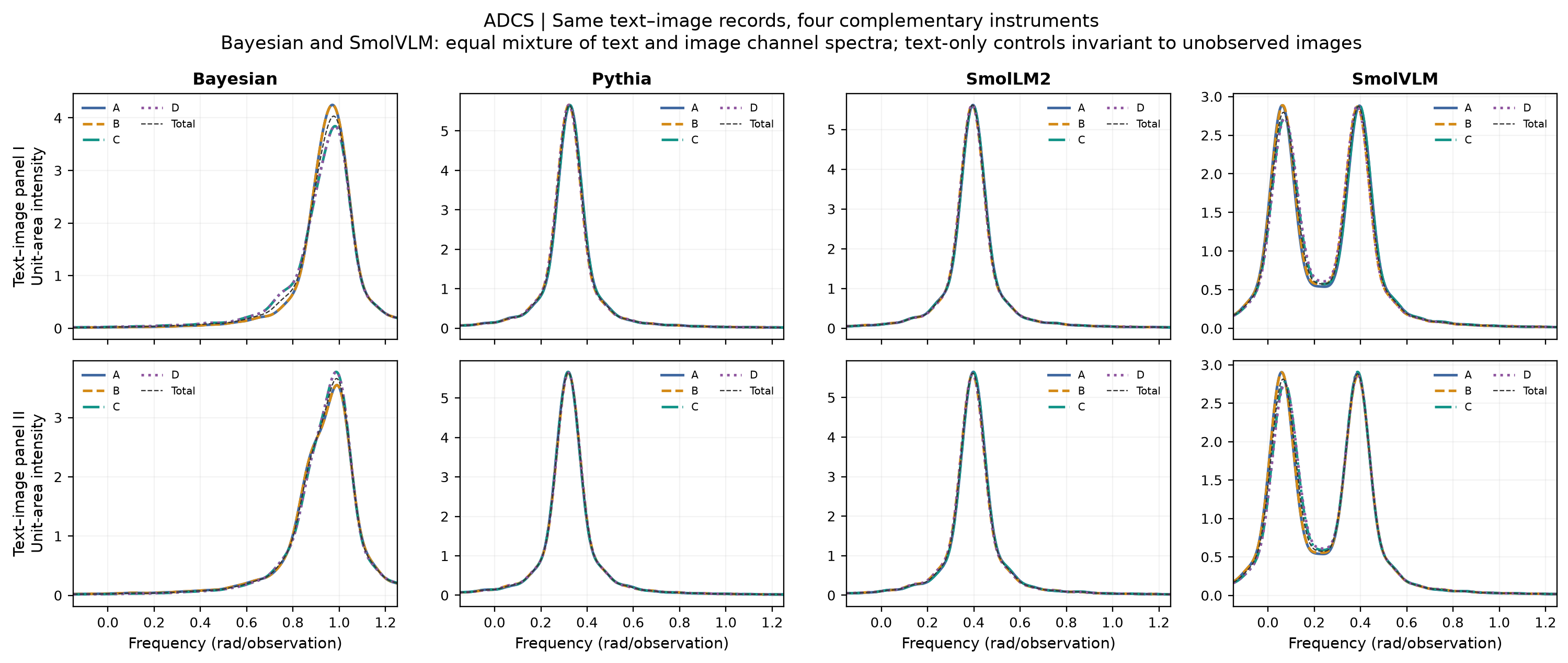}
\caption{Matched four-probe spectra for both crossed text--image panels. A/B vary text at low image diversity; A/C vary images at low text diversity. Bayesian and SmolVLM spectra combine two separately normalized channels; text-only image controls coincide.}
\label{fig:adcs_multimodal}
\end{figure}

\begin{figure}[!htbp]
\centering
\includegraphics[width=.98\textwidth]{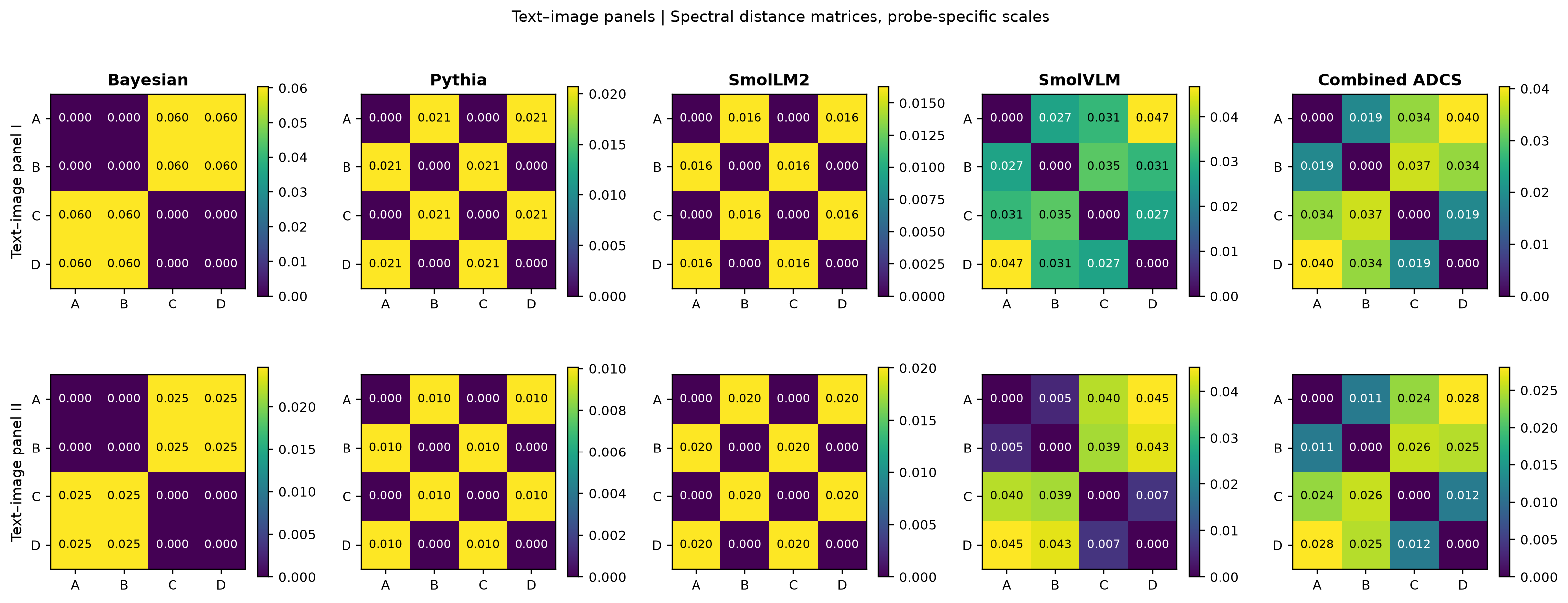}
\caption{Probe-specific distances and combined spectral distances for the same four text--image cells in both panels. Color scales are separately labeled to display each instrument's geometry.}
\label{fig:adcs_modmat}
\end{figure}

Figure~\ref{fig:adcs_multimodal} presents all four spectra for each cell of the two crossed panels; Fig.~\ref{fig:adcs_modmat} gives the corresponding similarity matrices. Equal inputs produce exactly equal text-only spectra under image-only changes. The Bayesian text-channel posterior is nearly saturated because of the known-family likelihood, a direct calibration example of how the selected observable can lose sensitivity to mixture composition. The visual Bayesian channel responds to spatial patterns; its mixed-channel measurement exhibits a larger visual contrast in Panel I than II, with no corrected endpoint detection in this expanded test family.

In Panel II, SmolLM2's two intended text contrasts have mean $H^2=.000402224$ and exactly invariant image-only controls. SmolVLM's primary mixed-channel measurement has mean visual $H^2=.00175299$ and mean text $H^2=.0000351513$. Both SmolLM2 text contrasts and both SmolVLM visual contrasts pass the expanded conditional tests (Holm-adjusted $p=.024$ across 48). The conditional image-concentration channel itself has the larger mean visual distance .00408846 reported in the earlier modality calibration; the primary mixed-channel distance is a different observable. Pythia also measures textual structure, with the Panel II mean text distance .000101080. Table~\ref{tab:adcs_modality} and Fig.~\ref{fig:adcs_sensitivity} summarize all primary modality responses, including the different Panel I response. The complete response matrix includes the small absolute distances and contrasts above the significance threshold, supplying the calibration profile of all four instruments.

\begin{table}[!htbp]
\centering\small
\caption{Four-probe modality characterization, $10^3$ times the mean squared Hellinger distance for the two matched text or image contrasts. The Bayesian and SmolVLM primary measurements are equal mixtures of their text and visual channel spectra. The exact image-only invariance of the two language-only probes is a matched-input control.}
\label{tab:adcs_modality}
\begin{tabular}{llrr}
\toprule
Panel & Probe & Text variation & Image variation\\
\midrule
Panel I & Bayesian & 0.00000 & 3.64643\\
 & Pythia & 0.42866 & 0.00000\\
 & SmolLM2 & 0.26450 & 0.00000\\
 & SmolVLM & 0.72994 & 0.96401\\
\midrule
Panel II & Bayesian & 0.00000 & 0.60600\\
 & Pythia & 0.10108 & 0.00000\\
 & SmolLM2 & 0.40222 & 0.00000\\
 & SmolVLM & 0.03515 & 1.75299\\
\bottomrule
\end{tabular}
\end{table}

The matched-input invariance of the language-only probes and the response of the conditional image channel identify complementary contextual information characteristics. The selected observables and the frozen checkpoints determine these response geometries. The separate channel results and earlier calibrations are given in Appendices~\ref{sec:modal} and \ref{sec:adcs_protocol}.

\section{Measurement calibration and relation to learning}
The phase-response theory is order-sensitive, and the experimental controls quantify the relative contributions of static concentration and temporal structure. In the stationary reference, all original--IID spectral affinities are at least .9892; at DIV .3, however, the original linewidth is about 24\% greater. The connected fluctuation spectrum resolves temporal structure more directly: 52.2--55.2\% of normalized power lies in $|\omega|\le .5$, versus 15.9\% for the IID reference. In the neural measurements, mean-only and within-record shuffled responses retain substantial separation for several principal contrasts. The complete controls are in Appendices~\ref{sec:freqcontrols} and \ref{app:controls}.

The fixed-prior invariance result (Appendix~\ref{app:identifiability}) further calibrates the information accessible to a probe: when the exposure subset is uniformly hidden, the marginal generic-template distribution is independent of its size. Complementary observables can resolve characteristics that are not present in one selected coordinate. Spectral similarity measures similarity of the chosen responses; task relevance and causal attribution require the corresponding controlled measurements \cite{attention}.

The published FactStat learning curves supply complementary evidence about contextual design. On the statistical-only structure, the analytical ideal-reference affinity has Spearman correlations of 1.000 and .967 with the reported ID factual accuracies at 3k and 4k iterations; $-\mathrm{DIV}$ gives the same ordering, and the 16k OOD correlation is zero. The comparisons use digitized published means, not the original per-run training observations. The retrospective regression and static/IID comparisons show that a structure-aware nominal count and static concentration are strong reference coordinates (Appendix~\ref{app:learning}). These results motivate the study of learning-aligned spectral measurements. The reported unembedding interventions in FactStat identify a complementary model component for such investigations.

\section{Outlook: training efficiency, model fingerprints and expert specialization}

\paragraph{Context-focused datasets and efficient LLM training.}
ADCS demonstrates a quantitative approach to identifying contextual information in datasets through frequency-domain representations. By characterizing dataset information within complementary probe-specific spectral response spaces, ADCS provides a theoretical foundation for designing context-focused datasets that enhance relevant information coverage while reducing contextual noise and redundancy. Such a capability opens a promising route toward more efficient LLM training, improved learning convergence, and more effective utilization of computational resources.

Contextual noise here refers to variation irrelevant or redundant relative to a specified learning objective and its selected observables. The mixture law provides a quantitative way to choose source proportions according to relevant spectral coverage and complementarity \cite{facts,doremi}. For an independently specified target spectrum $I_{\OAL}$, the mixture $I_{\bm w}=\sum_g w_g I_g$ can be compared through the prospective objective

\begin{equation}
 \min_{\bm w\in\Delta}\ 
 \bigl[1-A(I_{\bm w},I_{\OAL})\bigr]
 +\lambda\mathcal C(\bm w),
 \label{eq:selection}
\end{equation}

Here $\Delta$ is the simplex and $\mathcal C$ is acquisition or processing cost. Coverage, source reliability and budget constraints, together with complementary probes, help preserve relevant and rare contextual information. The linear calculation requires a fixed measurement protocol. Future matched-budget experiments will examine how context-focused mixtures affect learning convergence and overall computational efficiency.

\paragraph{Characteristic spectral fingerprints of LLMs.}
An important direction for further research is to establish the characteristic spectral fingerprints of LLMs and investigate their relationships with dataset context spectra. By examining the evolution of these spectral relationships across model architectures, attention layers, and training checkpoints, we aim to develop a deeper quantitative understanding of contextual information processing and learning dynamics.

A model fingerprint is defined on a fixed reference ensemble and observation protocol, in contrast to dataset characterization with a fixed model. Let $\phi_{\OAL,\theta}$ be a specified map from attention distributions to a descriptor. Then

\begin{equation}
 X_{g,\theta}(t)=\phi_{\OAL,\theta}(H_t),
 \qquad
 I_{g,\theta}(\omega)=\mathcal F_+[R_{g,\theta}](\omega)/(2\pi),
\end{equation}

The response follows the stationary protocol of Eq.~\eqref{eq:spectrum} or the finite-record protocol of Eq.~\eqref{eq:line}. Model architecture, tokenization, query support, attention aggregation, frequency mapping and broadening define the calibration coordinates. Teacher-forced and free autoregressive trajectories provide complementary measurements. Checkpoint-resolved spectra $I_{\theta_s,\OAL}(\omega\mid D)$ separate the learning coordinate $s$ from the token coordinate. Matched reference ensembles and learning curves will allow investigation of how the spectral relationship between a model and its training data relates to convergence, including layer- and head-resolved contextual sensitivities.

\paragraph{Expert-resolved context spectroscopy.}
The extension of ADCS to mixture-of-experts architectures will further enable investigations of expert-specific contextual sensitivity, routing behavior, and functional specialization. Recent studies motivate the importance of routing sparsity and fine-grained expert specialization \cite{zhu,lasy}. For a fixed router at checkpoint $s$, let $g_e(t;s)$ be the routing probability for expert $e$ at token step $t$. Substituting this observable for $X_g(t)$ defines an expert-resolved context spectrum; a top-$k$ assignment indicator supplies an alternative channel. For normalized routing probabilities, $\sum_e g_e(t;s)=1$. Overlap and mixture analysis across data groups and checkpoints can characterize complementary routing coverage, redundancy and changes in expert specialization. Sequential routing spectra and internal expert measurements supply complementary coordinates for future investigations.

Together, these research directions establish a pathway toward a unified frequency-domain framework connecting dataset information structure, model characteristics, and learning convergence. ADCS supplies the theoretical construction and quantitative measurement methodology for pursuing these relationships.

\section{Conclusion}
ADCS establishes a quantitative representation of contextual information dynamics through attention trajectories and their continuous frequency-domain line shapes. The theoretical construction provides normalized, order-sensitive spectra and a geometry of spectral overlap, mixture, and complementarity for fixed measurement instruments.

The first demonstrated application is dataset characterization. The calibrated statistical response distinguishes context count from statistical separation; the four-probe experiments reveal different relative relationships among the same dataset groups and complementary statistical, textual and visual characteristics. The matched controls establish the information resolved by the selected observables. Together these results generalize dataset characterization from nominal diversity to a family of measurable response spaces.

The general model--dataset response map supplies the foundation for subsequent studies of model fingerprints, context-focused learning and expert specialization.

\section*{Impact and outlook}
ADCS provides a mathematical framework for analyzing selected contextual information dynamics in LLMs through attention trajectories and continuous frequency-domain observables. Complementary statistical and neural instruments enable quantitative characterization of datasets and provide a foundation for transparent context-focused data engineering. Future investigations of dataset--model spectral relationships offer promising opportunities for resource-aware training, model characterization and expert specialization. In these applications, probe-specific measurements together with semantic, quality, fairness, privacy and licensing assessments can help preserve relevant and underrepresented information. The present evidence consists of controlled statistical reconstructions, constructed text--image collections, published aggregate learning outcomes and measurements of pinned model checkpoints.

\section*{Data, code, and disclosure}
The ancillary material archives the reconstructed generator pools, input records, model revisions, measured attention trajectories, calibration specifications, statistical diagnostics, numerical summaries, digitized published means, and reproduction scripts. The 164 primary group spectra and 24 totals can be regenerated from the archived trajectories. Redundant spectrum CSVs are regenerated by the analysis scripts; the original numerical archives are preserved. The public FactStat generator and source study are available at \cite{facts,factcode}. Public pretrained weights are obtained from their original providers rather than redistributed. Earlier and expanded measurements share some inputs and are not independent replications.

Generative AI tools (ChatGPT and coding assistance) were used substantively in developing mathematical formulations and proofs, exploring related literature, designing and refining experiments, implementing and debugging code, generating synthetic stimulus templates and image-generation procedures, analyzing numerical data, producing figures, and drafting and revising the manuscript. The pretrained language models used as measurement probes are described in the methods. Numerical claims are based on executed calculations and archived inputs and outputs. The author is responsible for verifying the scientific content, derivations, code, and claims.

\clearpage
\appendix

\section{Additional Mathematical Details}
\label{app:math}
\paragraph{Finite response and resolution.}
Expanding Eq.~\eqref{eq:periodogram} gives the Fourier coefficients
\[
 \widehat R_r(n)=\frac{1}{T+1}\sum_{t=0}^{T-n}
 \exp\left[-i\alpha\sum_{j=t}^{t+n-1}x_j\right],
 \qquad 0\leq n\leq T.
\]
The first lag encodes a characteristic function of one-time values; higher lags encode characteristic functions of contiguous sums. Only one chosen frequency scale is retained at each lag; even all these coefficients do not identify an arbitrary ordered trajectory. Reversal leaves every multiset of contiguous sums unchanged. In the stationary case a uniform independent initial phase makes $z$ stationary in phase, with correlation given by Eq.~\eqref{eq:stationary}. The corresponding spectral measure is nonnegative; exponential damping preserves positivity. For a constant observable the finite undamped spectrum is a shifted Fej\'er kernel. Its infinite-record limit is a delta measure, broadened to Eq.~\eqref{eq:poisson} for $\gamma>0$. At 59 observations and $\gamma=.03$ the instrumental constant-response FWHM is approximately .125 rad/token.

\begin{figure}[!htbp]
\centering
\includegraphics[width=.48\textwidth]{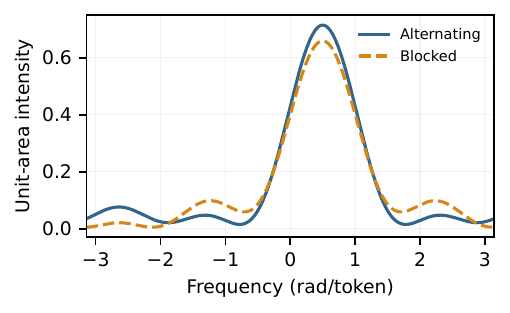}
\caption{Explicit order-sensitive example from Proposition~\ref{prop:order}: $x=(0,1,0,1)$ and $y=(0,0,1,1)$. Their histograms, means and variances are identical. With $\alpha=1$, $\gamma=.03$, and the finite estimator, $H^2=.0216854$ on a 4,096-point grid.}
\end{figure}

\paragraph{Stability with respect to the attention trajectory.}
For equal-length records $r,r'$, let $f_r$ be the complex Fourier amplitude in Eq.~\eqref{eq:periodogram}, normalized so that $\int|f_r|^2=1$. The reverse triangle inequality gives
\[
 H^2(k_0(r,\cdot),k_0(r',\cdot))
 =\tfrac12\int(|f_r|-|f_{r'}|)^2\,d\omega
 \le\tfrac12\int|f_r-f_{r'}|^2\,d\omega
 =\frac{1}{2(T+1)}\sum_{t=0}^T|z_t-z'_t|^2 .
\]
Joint convexity of squared Hellinger distance, followed by convolution contraction, yields for any coupling of equal-length record laws
\[
 H^2(I_\Pi(\cdot\mid D),I_\Pi(\cdot\mid D'))
 \le\frac{1}{2(T+1)}\sum_{t=0}^T
 \E\left[\min\left\{4,\alpha^2\left(\sum_{s<t}(x_s-x'_s)\right)^2\right\}\right].
\]
This upper bound assumes the same probe, scale, length and damping. It is not a lower bound on distinguishability. Small differences in accumulated phase can lead to almost coincident spectra.

\paragraph{Overlap geometry.}
The affinity matrix is the Gram matrix of $\sqrt{I_i}$ in $L^2$, hence positive semidefinite. The effective number in Eq.~\eqref{eq:deff} is the order-two inverse purity of a weighted Gram operator, rather than the Shannon-entropy exponent of the Vendi score. A weighted concatenation of square-root spectra defines a metric on a product of probe-response spaces when the weights are positive and fixed; it remains a pseudometric on data laws.

\clearpage

\section{Observable-aligned statistical reference}\label{app:stat_reference}
\subsection{From full contexts to an observable}
Let $R_{0:T}$ denote a trajectory drawn from a data-group law $P_g$. A target observable $\OAL$ specifies a statistic of an output or process of scientific interest. Following OAL, a candidate representation $\phi_{\OAL}$ is sufficient for an observable if an appropriate reduced process law preserves its value within the chosen tolerance. For a family of environments $\mathcal E$, this criterion can be expressed as
\begin{equation}
 \sup_{e\in\mathcal E}d_{\OAL}\bigl(\OAL[P_e],\OAL[\widehat P_{\phi,e}]\bigr)\leq\epsilon .
 \label{eq:suff}
\end{equation}
Sufficiency is conditional on the observable, the comparison law and the environments. It is a research criterion, not an established property of the descriptor used below.

The target learning observable in the case study is factual recall from an autoregressively generated completion. Contextual concentration provides a tractable data-side measurement of the contextual information structure. Its relation to the target learning observable is investigated separately. The accumulated-response construction extends pairwise token statistics by evaluating a functional of the ordered trajectory.

\subsection{Context-induced attention dynamics}
Let $H_t$ be the available context at computational step $t$, and $D_i$ a probability law associated with candidate contextual mode $i$. For group $g$ and fact $f$, assign prior probabilities $p_g(i\mid f)$. Define a Bayesian attention factor
\begin{equation}
 a_{g,i}(t\mid f)=
 \frac{p_g(i\mid f)D_i(H_t)}
 {\sum_jp_g(j\mid f)D_j(H_t)} .
 \label{eq:attention}
\end{equation}
The denominator is positive on sampled contexts by assumption. This Bayesian attention factor quantifies a relationship between a discrete observed history and each candidate context law. Its evolution along the token coordinate provides the analytical attention trajectory for this study, rather than measured Transformer query--key weights. A concentration observable is
\begin{equation}
 X_g(t)=\sum_i a_{g,i}(t\mid f)^2,\qquad
 \frac{1}{m}\leq X_g(t)\leq 1,
 \label{eq:focus}
\end{equation}
for $m$ supported modes. Its reciprocal is an instantaneous effective number of attended modes. Identical context laws should be merged when the descriptor is intended to distinguish statistical laws rather than arbitrary labels.

Let $c$ denote the true contextual template together with its generator pool, fixed within a sequence. Conditional centering separates relaxation within a context from static differences among contexts:
\begin{align}
 \mu_c&=\E[X_g(t)\mid c],\quad \delta X_g(t)=X_g(t)-\mu_c,\\
 K_g(\tau)&=\E_c\E[\delta X_g(t)\delta X_g(t+\tau)\mid c],\\
 C_g^{\rm conn}(\tau)&=K_g(\tau)/K_g(0),\quad K_g(0)>0.
 \label{eq:connected}
\end{align}
For a stationary mixing conditional process, this normalized connected correlation tends to zero at long lag. If $X_g$ is constant, the connected variance is zero and normalized correlation is undefined. Global rather than conditional centering can retain a static covariance plateau $\operatorname{Var}_c(\mu_c)$. That plateau is informative and must not be mistaken for a failure of numerical convergence.

For a uniform prior on the $m$ candidate labels, the expectation in Eq.~\eqref{eq:focus} has a useful information-theoretic interpretation. Let $C$ denote the candidate label and $H$ the sampled context, with the fact and generator pool fixed. Write $p_H(h)=m^{-1}\sum_iD_i(h)$. Then
\begin{align}
 \E X_g
 &=\frac{1}{m^2}\sum_i\sum_h\frac{D_i(h)^2}{p_H(h)},\\
 \chi^2(P_{C,H}\Vert P_C P_H)&=m\,\E X_g-1 .
 \label{eq:chi}
\end{align}
The second identity follows by expanding the Pearson divergence $\sum_{i,h}(P_{C,H}-P_CP_H)^2/(P_CP_H)$; zero-mass terms are omitted. The same result holds for densities by replacing sums with integrals. Thus $X_g$ quantifies context-identification concentration under the probe's prior, not factual correctness. At fixed $m$, greater statistical distinguishability can raise the concentration; varying $m$ also changes its normalization. This is why opposite peak shifts under the two experimental operations need not be contradictory.

\subsection{Context line shape from the attention response}
A fluctuation power spectral density is the Fourier transform of $K_g$. ADCS additionally constructs a line-shape response sensitive to accumulated fluctuations. We choose the common information-frequency map
\begin{equation}
 \nu_g(t)=\alpha X_g(t),
 \label{eq:map}
\end{equation}
where $\alpha$ is in rad per computational step per unit concentration. The descriptor and frequency scale define the instrument independently of the measured training curves. Alternative observable-aligned maps provide complementary spectral measurements.

The phase propagator and mean response are
\begin{equation}
 U_g(n)=\exp\left[-i\sum_{t=0}^{n-1}\nu_g(t)\right],
 \quad R_g(n)=\E[U_g(n)],\quad R_g(0)=1.
 \label{eq:response}
\end{equation}
This is a characteristic functional of accumulated attention dynamics, not a two-point correlation of $X_g$ itself. Its expansion involves multi-time moments and, in general, higher cumulants. Extend $R_g$ by $R_g(-n)=R_g(n)^*$ and introduce a common resolution broadening $\gamma\geq0$. The response spectrum is
\begin{equation}
 I_g(\omega)=\frac{1}{2\pi}\sum_{n=-\infty}^{\infty}
 R_g(n)e^{-\gamma |n|}e^{i\omega n},
 \quad -\pi\leq\omega<\pi .
 \label{eq:spectrum}
\end{equation}
To justify nonnegativity, consider stationary $X_g(t)$ and an independent uniform initial phase for the unit-modulus phase process $Z_{t+1}=Z_t\exp[-i\nu_g(t)]$. Its autocorrelation $\E[Z_{t+n}Z_t^*]$ is $R_g(n)$. Thus the corresponding spectral measure is nonnegative; multiplication by $e^{-\gamma|n|}$ preserves positive definiteness. For $\gamma>0$ the broadened response is absolutely summable and yields an ordinary nonnegative spectral density with integral $R_g(0)=1$. The finite sum uses $|n|\leq L$; for $\gamma>0$, $|R_g(n)|\leq1$ gives a uniform truncation-error bound $e^{-\gamma(L+1)}/[\pi(1-e^{-\gamma})]$ before normalization. Numerical nonnegativity and area conservation are checked separately.

For $\gamma>0$, exponential damping and $|R_g(n)|\leq1$ ensure uniform convergence of the Fourier series on the real frequency axis (and analytic continuation to $|\operatorname{Im}\omega|<\gamma$). Thus the line shape is a continuous, indeed real-analytic, $2\pi$-periodic function of a continuous frequency coordinate, although its underlying context history and token coordinate are discrete. The Fourier grid samples this function; it does not convert token steps into continuous physical time or recover every token relationship. This provides a mathematical basis for quantitative spectral relationships between categorical contexts.

If $X_g(t)=x_0$ identically, the undamped spectrum is a periodic delta measure at $\omega=\alpha x_0$ modulo $2\pi$. Under common broadening,
\begin{equation}
 I_0(\omega)=\frac{1-r^2}{2\pi[1+r^2-2r\cos(\omega-\alpha x_0)]},
 \qquad r=e^{-\gamma}.
 \label{eq:ideal}
\end{equation}
This limit calibrates the spectral frequency and resolution and, with $x_0=1$, defines an ideal-concentration reference. It characterizes concentration rather than factual correctness.

\subsection{Group, ensemble and overlap measures}
For group weights $w_g\geq0$, $\sum_g w_g=1$, the group-conditioned mixture response is $R_{\rm tot}(n)=\sum_g w_gR_g(n)$. Linearity gives
\begin{equation}
 I_{\rm tot}(\omega)=\sum_g w_g I_g(\omega).
 \label{eq:mixture}
\end{equation}
The mixture law enables quantitative comparison of candidate source weights through their existing group-conditioned spectra. The original group conditioning is retained; recomputing the nonlinear posterior in Eq.~\eqref{eq:attention} on a pooled corpus would define a different measurement.

\clearpage

\section{Statistical calibration protocols and complete results}\label{app:stat_protocol}

\subsection{Reconstructed data-side numerical protocol}
The public generator \cite{factcode} specifies independent Dirichlet$(1,1,1)$ transition rows and a stationary initial law for the first-order Markov background. We reconstruct 64 pools of ten Markov matrices using NumPy's default random generator with seed 20261204. The reconstructed matrices and exposure masks define a controlled statistical ensemble rather than the original training realizations. Our uniform-$m$ subset analysis represents the idealized exposure mechanism in expectation; we use the first $m$ exchangeable templates in each pool, coupling the simulated groups.

Let $h=(z_1,\ldots,z_W)$ be a rolling window of $W=6$ generic tokens. In template $i$,
\begin{equation}
 D_i(h)=\pi_i(z_1)\prod_{k=1}^{W-1}M_i(z_k,z_{k+1}),
 \label{eq:markov}
\end{equation}
where $\pi_i$ is stationary and $M_i$ is the transition matrix. The Markov process on the $3^W=729$ window states shifts the oldest token out and appends a new token. Its row-stochastic transition matrix is $P_i$ and its stationary window law is $\bm p_i$. For a fixed group-conditioned descriptor,
\begin{align}
 \mathcal T_{g,i}&=\operatorname{diag}
   \bigl(e^{-i\alpha X_g(h)}\bigr)P_i,\\
 R_g(n)&=\frac{1}{m}\sum_{i=1}^m
      \bm p_i^{\mathsf T}\mathcal T_{g,i}^{n}\bm 1 .
 \label{eq:tilted}
\end{align}
Equation~\eqref{eq:tilted} is exact within each reconstructed pool, followed by averaging over pools. A sparse shift-and-append recurrence replaces explicit matrix multiplication and avoids sampling individual trajectories or fitting an exponential decay.

We use $\alpha=1$, $\gamma=0.03$, 400 response steps, 96 connected-correlation lags in the initial workflow (192 in the additional connected-PSD validation), and a 16,384-point Fourier transform. The stationary extension to 400 generic-token steps exceeds the source experiment's sequence length and is a model extension, not observed attention over 400 generated tokens. The frequency axis is in rad per \emph{generic-token} step. No Transformer training or fitting to the published accuracy values is involved in this analytical spectral construction. Each original group has equal weight in the pooled spectrum. Resampling the 64 generator pools jointly across groups (200 replicates; 4096-point FFT for bootstrap) characterizes simulation variation conditional on modeling choices, not uncertainty across the original neural-network runs.

\subsection{Two controlled operations and frequency-domain diagnostics}
\label{sec:controlledmethods}
The original DIV sweep changes the number $m$ of context modes exposed per fact. To isolate statistical separation independently of this count, we hold $m=5$ and $\mathrm{DIV}=0.5$ fixed and interpolate each transition matrix toward the within-pool arithmetic mean $\overline M=m^{-1}\sum_{i=1}^mM_i$:
\begin{equation}
 M_i(\lambda)=(1-\lambda)\overline M+\lambda M_i,\qquad
 0\leq\lambda\leq1.
 \label{eq:lambda}
\end{equation}
The matrices remain row stochastic, and their RMS deviation from the pool mean scales linearly with $\lambda$. For $\lambda\in\{0,0.1,0.25,0.5,0.75,1\}$ we recompute the stationary distribution, rolling-window likelihood, attention posterior and response spectrum. The same 64 pools, $W=6$, $\alpha=1$, $\gamma=0.03$, 400 response steps and 16,384-point FFT are retained. At $\lambda=0$ we retain five candidate labels even though their laws are identical; thus $X=1/5$. This is the continuous limit of the fixed-label probe. Merging identical laws at this endpoint would instead give $X=1$, reflecting a different representation, not a physical discontinuity.

To distinguish the role of temporal correlations from the one-time descriptor distribution, we independently resample $X$ conditional on each true template and generator pool. This preserves the full conditional marginal law of $X$ and the static mixture, while removing serial dependence within a template. It does not shuffle the raw tokens or change the exposure prior. The conditional IID response is
\begin{equation}
 R_g^{\rm IID}(n)=
 \E_{i,\,{\rm pool}}\left[
 \left(\E[e^{-i\alpha X_g}\mid i,{\rm pool}]\right)^n
 \right].
 \label{eq:iid}
\end{equation}
Its line shape is computed by the same Fourier convention and broadening as the original. We compare peak positions, FWHM, and the affinity $A(I_g,I_g^{\rm IID})$ directly in frequency space.

For a complementary diagnostic of temporal fluctuations, define
\begin{equation}
 S_g(\omega)=\frac{1}{2\pi}
 \sum_{\tau=-\infty}^{\infty}
 K_g(\tau)e^{-\gamma|\tau|}e^{i\omega\tau},
 \quad
 \int_{-\pi}^{\pi}S_g(\omega)\,d\omega=K_g(0),
 \label{eq:psd}
\end{equation}
where $K_g$ is the conditionally centered covariance in Eq.~\eqref{eq:connected}. The numerical sum includes lags $0$ through $192$ and the common Fourier grid. The unit-variance density $S_g/K_g(0)$ isolates spectral shape; for the conditional IID process it is $1/(2\pi)$. For constant $X$, the variance vanishes and the normalized fluctuation density is undefined. The connected PSD is not the context line shape of Eq.~\eqref{eq:spectrum}: it specifically diagnoses second-order temporal structure. All comparative results below are reported in the frequency domain.

\subsection{Complete numerical calibration}

\begin{table}[!htbp]
 \centering\small
 \caption{Spectral characteristics and overlap for reconstructed statistical context laws. $A_*$ denotes affinity to ideal concentration $X=1$; $A_{\rm tot}$ and $A_{-g}$ denote affinity to the pooled and leave-one-out group spectra. Last column: 5th--95th percentile generator-bootstrap interval for $A_{-g}$.}
 \label{tab:results}
 \begin{tabular}{rrrrrrrr}
 \toprule
 DIV & $\E X$ & Peak & FWHM & $A_*$ & $A_{\rm tot}$ & $A_{-g}$ & 90\% interval\\
 \midrule
 0.1&1.000&1.000&0.060&1.000&0.634&0.514&[0.502, 0.528]\\
 0.2&0.830&0.923&0.325&0.759&0.855&0.819&[0.801, 0.836]\\
 0.3&0.713&0.639&0.409&0.596&0.918&0.898&[0.888, 0.907]\\
 0.4&0.626&0.565&0.327&0.512&0.955&0.945&[0.936, 0.951]\\
 0.5&0.556&0.487&0.254&0.445&0.961&0.951&[0.944, 0.958]\\
 0.6&0.505&0.441&0.230&0.404&0.954&0.944&[0.938, 0.949]\\
 0.7&0.464&0.388&0.229&0.373&0.940&0.926&[0.920, 0.932]\\
 0.8&0.430&0.368&0.207&0.350&0.917&0.897&[0.891, 0.904]\\
 0.9&0.399&0.346&0.197&0.326&0.889&0.860&[0.850, 0.869]\\
 \bottomrule
 \end{tabular}
\end{table}

\begin{table}[!htbp]
 \centering\small
 \caption{Fixed-count line-shape characteristics. $\Delta_M$ is the RMS spread of transition-matrix entries around the within-pool mean; $\omega_p$ and FWHM are in rad per generic token. $A_0$ and $A_1$ denote affinities to the $\lambda=0$ and $\lambda=1$ line shapes, respectively.}
 \label{tab:lambda}
 \begin{tabular}{rrrrrrr}
 \toprule
 $\lambda$ & $\Delta_M$ & $\E X$ & $\omega_p$ & FWHM & $A_0$ & $A_1$\\
 \midrule
 0.00&0.0000&0.2000&0.2002&0.0600&1.0000&0.4704\\
 0.10&0.0207&0.2042&0.2040&0.0602&0.9988&0.4747\\
 0.25&0.0518&0.2257&0.2247&0.0654&0.9614&0.5036\\
 0.50&0.1036&0.2987&0.2849&0.0993&0.7714&0.6568\\
 0.75&0.1554&0.4097&0.3708&0.1572&0.6013&0.8863\\
 1.00&0.2072&0.5565&0.4867&0.2540&0.4704&1.0000\\
 \bottomrule
 \end{tabular}
\end{table}

\subsection{Spectral controls for temporal structure}
\label{sec:freqcontrols}
\begin{figure}[!htbp]
 \centering
 \includegraphics[width=\linewidth]{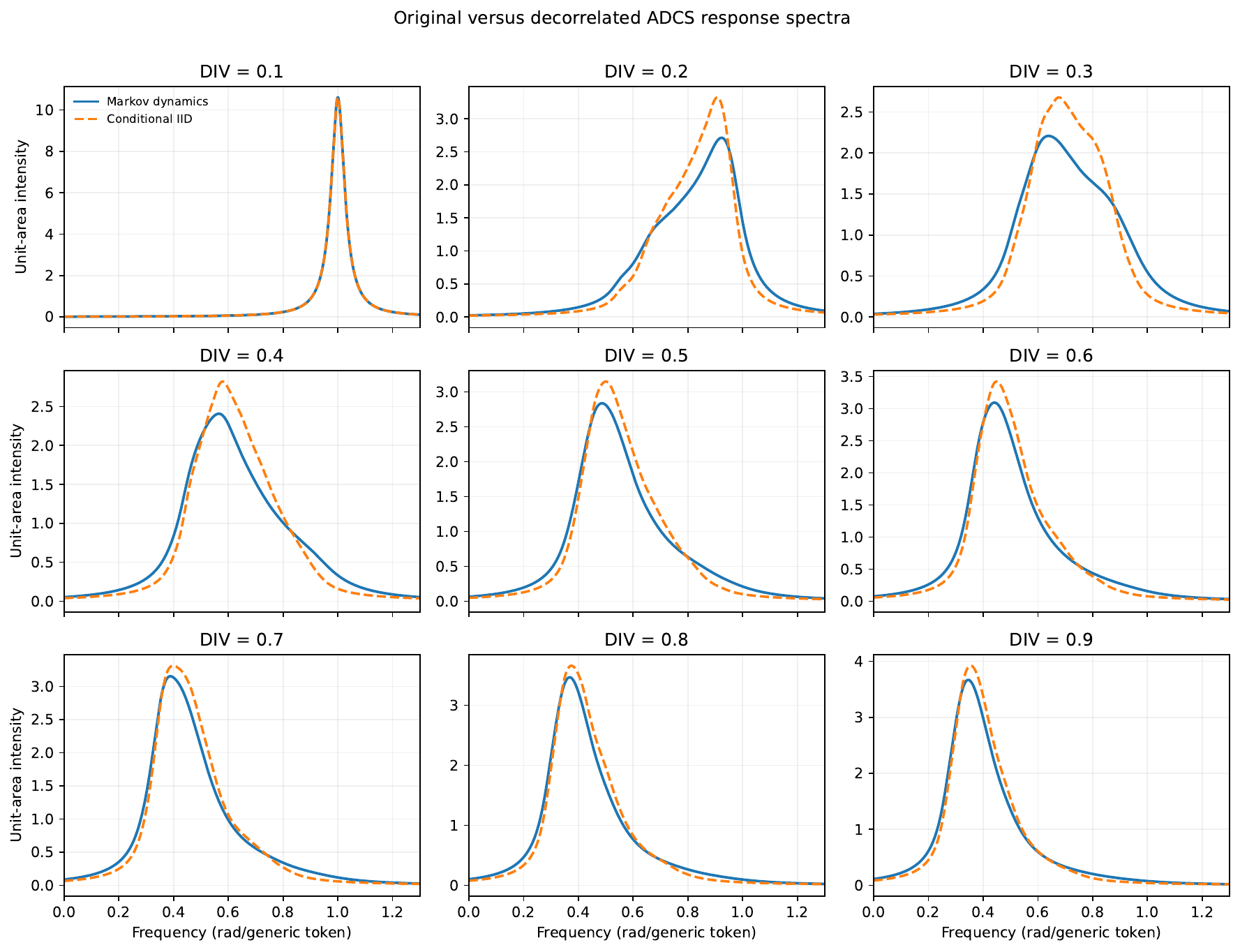}
 \caption{Original and conditional IID response line shapes for each of the nine DIV groups, with identical broadening and normalization.}
 \label{fig:iidlines}
\end{figure}

The original Markov response and the conditional IID response of Eq.~\eqref{eq:iid} are compared without changing the instantaneous descriptor distributions. Figure~\ref{fig:iidlines} shows the frequency-domain comparison. The largest absolute FWHM difference occurs at DIV 0.3: 0.4089 for the original dynamics versus 0.3299 for conditional IID, approximately 24\% broader. Thus serial dependence can affect the context line shape at fixed conditional one-time laws.

\begin{table}[!htbp]
 \centering\small
 \caption{Frequency-domain diagnostics. $A_{\rm dyn}=A(I_g,I_g^{\rm IID})$; $A_{\rm PSD}$ compares the unit-variance connected PSD with the flat IID reference; $F_{\rm low}$ is normalized fluctuation power in $|\omega|\leq0.5$. Dashes indicate undefined normalization for zero variance.}
 \label{tab:iid}
 \begin{tabular}{rrrrrr}
 \toprule
 DIV & FWHM & IID FWHM & $A_{\rm dyn}$ & $A_{\rm PSD}$ & $F_{\rm low}$\\
 \midrule
 0.1&0.0600&0.0600&1.0000&--&--\\
 0.2&0.3250&0.2601&0.9922&0.8710&0.5464\\
 0.3&0.4089&0.3299&0.9892&0.8688&0.5515\\
 0.4&0.3273&0.3046&0.9920&0.8738&0.5430\\
 0.5&0.2540&0.2498&0.9940&0.8810&0.5308\\
 0.6&0.2299&0.2177&0.9953&0.8848&0.5251\\
 0.7&0.2288&0.2294&0.9960&0.8865&0.5219\\
 0.8&0.2069&0.2134&0.9961&0.8852&0.5249\\
 0.9&0.1967&0.1955&0.9967&0.8868&0.5227\\
 \bottomrule
 \end{tabular}
\end{table}

\begin{figure}[!htbp]
 \centering
 \includegraphics[width=.86\linewidth]{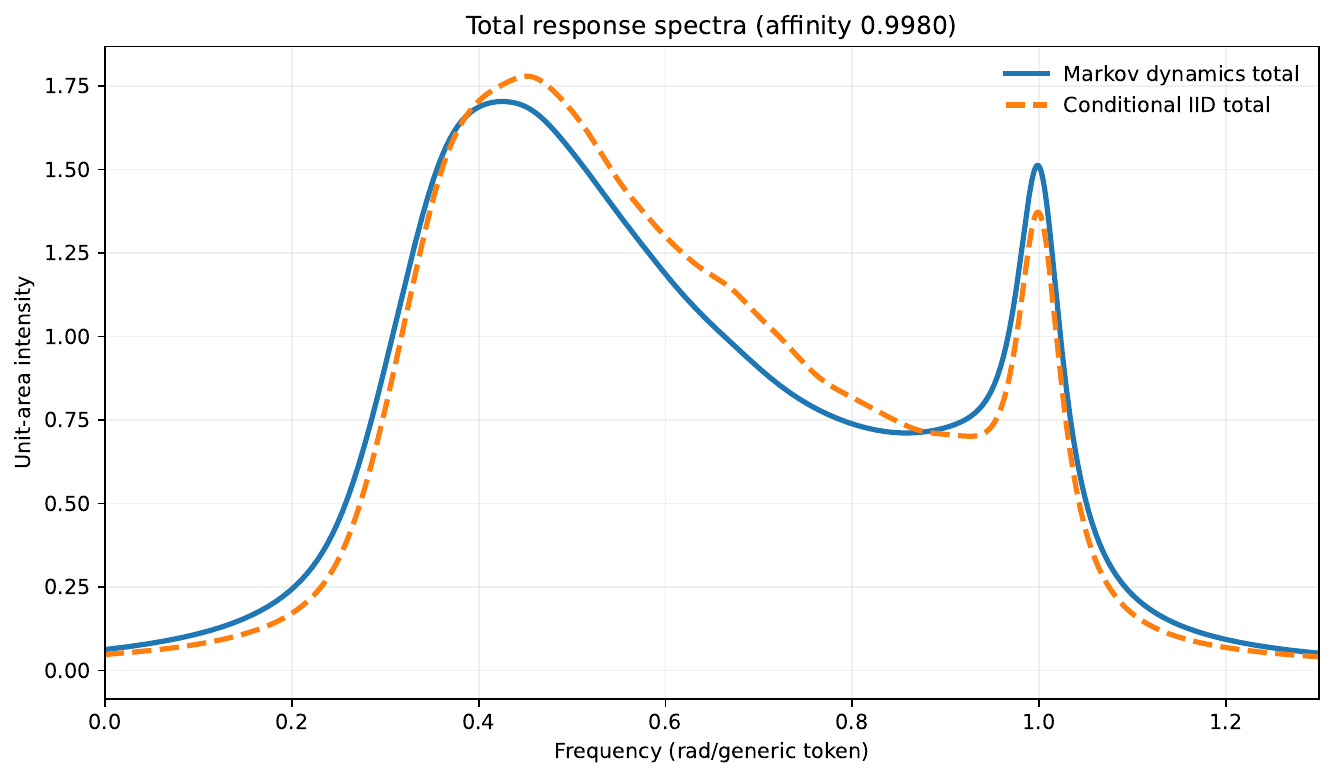}
 \caption{Equal-weight pooled line shapes of the original and conditional IID processes. Their affinity is 0.99796. Pooling may conceal group-specific dynamical differences.}
 \label{fig:iidtotal}
\end{figure}

The matched controls quantify the contribution of static concentration to the accumulated-phase response: all original--IID line-shape affinities are at least 0.9892, and the pooled affinity is 0.99796 (Fig.~\ref{fig:iidtotal}). The intermediate-diversity maximum of leave-one-group-out affinity persists after resampling; at DIV 0.5 the value changes from 0.9514 to 0.9324. These measurements establish that the line shapes contain substantial information from one-time concentration laws and static mixtures, in addition to their order-sensitive response.

\begin{figure}[!htbp]
 \centering
 \includegraphics[width=\linewidth]{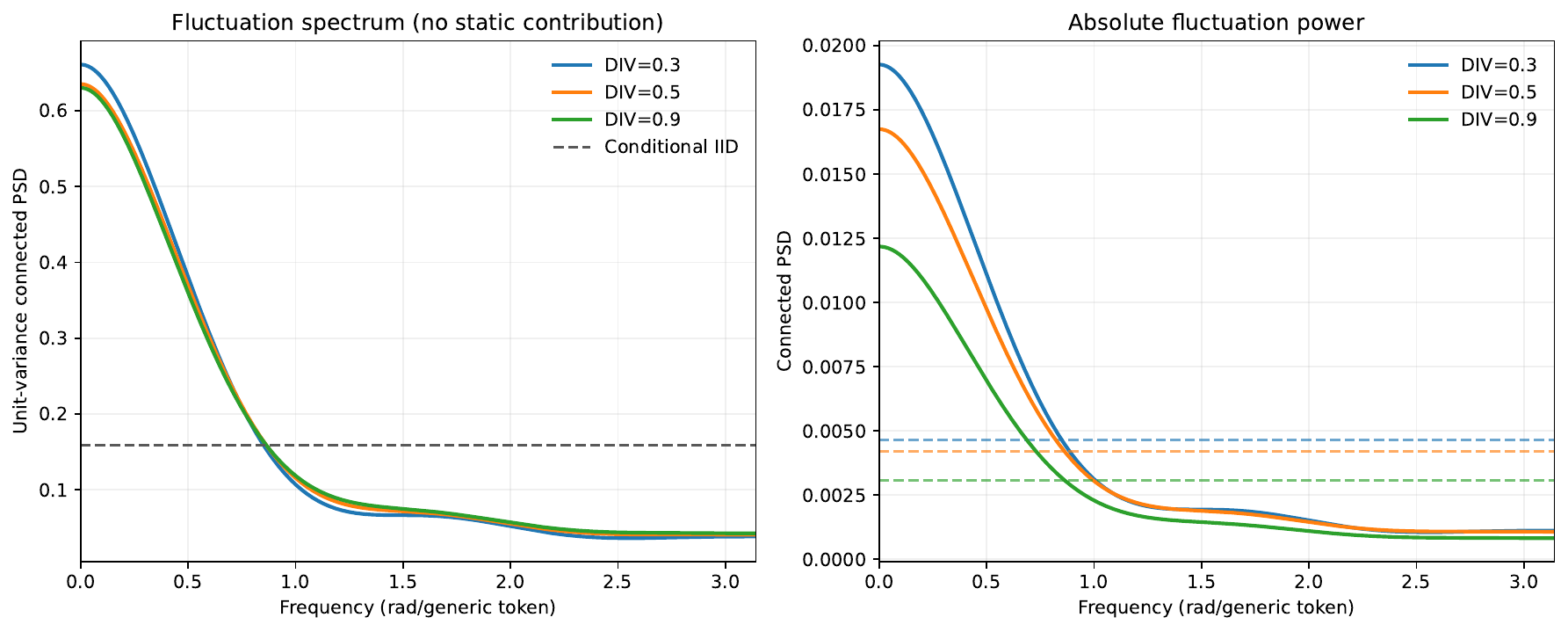}
 \caption{Connected fluctuation spectra for representative diversity groups. Left: unit-variance density and flat IID reference. Right: absolute fluctuation power and matched-variance IID references. The positive-frequency half is shown; all overlaps and power integrals use the full two-sided domain.}
 \label{fig:connectedpsd}
\end{figure}

The connected fluctuation spectrum provides a more targeted temporal diagnostic. For all nonconstant original groups, 52.2--55.2\% of normalized fluctuation power lies within $|\omega|\leq0.5$, compared with $0.5/\pi\approx15.9\%$ for the independent process. The normalized PSD affinities to the flat reference range from 0.869 to 0.887. The connected PSD resolves a characteristic low-frequency contribution to the attention dynamics, with comparatively similar normalized fluctuation shapes across the diversity groups (Fig.~\ref{fig:connectedpsd}). The phase-response line shape remains the primary spectroscopic representation, with connected PSD as a complementary probe of temporal memory.

\subsection{Fixed-prior invariance and identifiability}\label{app:identifiability}

An essential counterexample clarifies dependence on the probe. Suppose the $m$-element exposure set $S$ is uniform among all subsets of a fixed pool of $N$ templates. A template is sampled uniformly from $S$. Then
\begin{equation}
 \Pr(i)=\Pr(i\in S)\Pr(i\mid i\in S)=
 \frac{m}{N}\frac1m=\frac1N .
\end{equation}
If a single generic-context descriptor uses a common global prior over all $N$ laws, its response averaged over exposure sets is
\begin{equation}
 R_{\rm fixed}(n)=\frac1N\sum_{i=1}^N
     \E_i\left[\exp\left(-i\alpha\sum_{t=0}^{n-1}
                     X_{\rm fixed}(H_t)\right)\right],
\end{equation}
independent of $m$. Its spectrum is therefore the same for every nominal DIV in this idealized ensemble. The group-dependent spectra in Fig.~\ref{fig:all} arise because the prior is fact-conditioned on the allowed subset. The subset is known to our statistical probe; no evidence establishes that a trained LLM has learned it. This invariance is an important diagnostic.

\begin{figure}[!htbp]
 \centering
 \includegraphics[width=.88\linewidth]{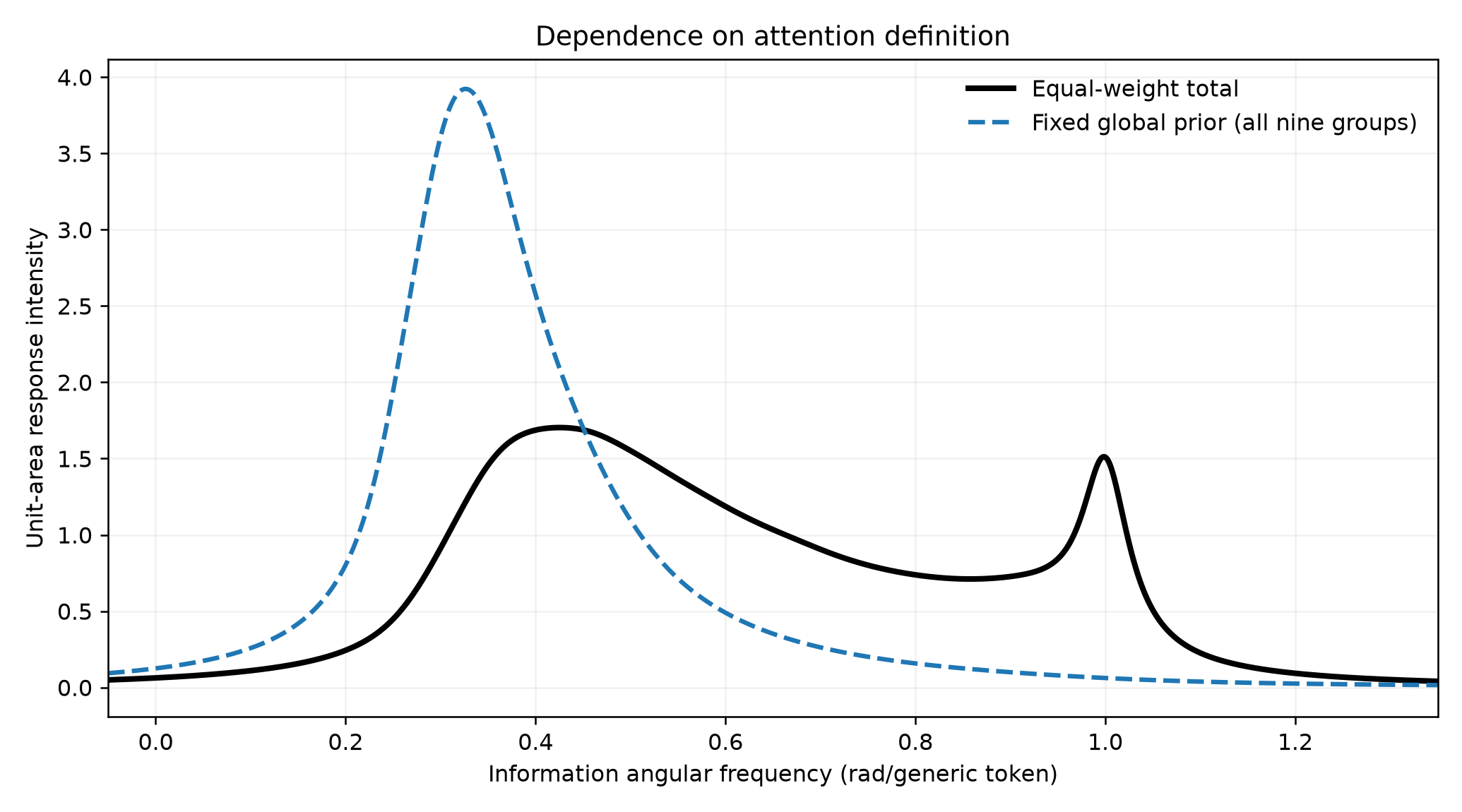}
 \caption{Equal-weight mixture of group-conditioned spectra versus the common-prior control. Under uniform exposure-subset averaging, the latter is independent of nominal diversity. The constructions describe different attention variables.}
 \label{fig:fixed}
\end{figure}

\subsection{Observable alignment and complementary measurements}
The selection of an observable and instrument is a defining element of ADCS theory. Contraction characterizes the resolution of a measurement, while the mixture and product-space constructions establish quantitative relationships in the measured response spaces. For positional-only contexts, generic statistical laws coincide and a generic-law projection can merge them; a full post-source posterior can instead identify the unique positional template. The fixed common-prior bank in Section~\ref{sec:adcs_study} provides a complementary calibrated response. Together, these examples and the multimodal controls demonstrate how the choice of observable determines the contextual information resolved by an instrument.

The measured line shapes quantify selected relational information. The many-to-one attention readout and its spectral symmetries, including record reversal, define equivalence classes of responses. Spectral similarity is therefore a measure of similarity in the selected observable space; the semantic and causal significance of that similarity is a further question addressed by task-specific measurements and interventions \cite{attention}. The structural, statistical, textual and visual contrasts demonstrate the characterization of controlled collections through calibrated Bayesian banks and frozen neural checkpoints. These controlled collections provide explicit reference conditions for subsequent calibration on natural corpora and independently sampled model and data families.

Matched static and temporal controls quantify contributions from concentration distributions, cumulative dynamics and temporal ordering. Static concentration accounts for substantial separation in several principal contrasts; the connected fluctuation spectra and the order-sensitive response construction supply complementary descriptions of temporal information. This calibration establishes the information content of the selected measurement. Further work can exploit different observables and spectral channels to investigate the contextual characteristics relevant to particular learning objectives.

\clearpage

\section{Finite-record calibration on matched statistical contexts}
\label{sec:neural}
\subsection{Common frozen probes}
\begin{figure}[!htbp]
\centering
\includegraphics[width=\textwidth]{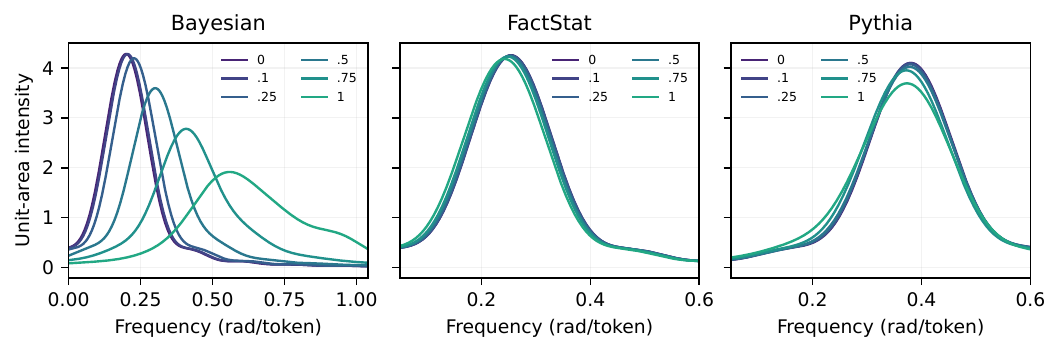}
\caption{Matched finite-record spectra at fixed nominal count ($m=5$), varying $\lambda$ from 0 to 1. Bayesian posterior, FactStat and Pythia local attention are distinct observables. The sequence records and finite-record resolution conventions are matched; the Bayesian reference additionally knows the allowed subset. Absolute frequencies need not match across probes.}
\label{fig:neural}
\end{figure}
We train a single reference checkpoint of the official four-layer, four-head relative-position FactStat architecture (79,019 parameters) on reconstructed data at $m=5$ for 400 AdamW updates, then freeze it across all conditions. A second probe uses the public Pythia-70M-deduped checkpoint \cite{pythia}, with a fixed injective mapping from 203 synthetic symbols to individual token IDs. This is symbolic input, not natural-language evaluation. Neither neural probe receives the exposure masks or nominal DIV.

For one reconstructed generator pool, 100 factual pairs each supply a held-out length-50 record per condition. The source and target positions are fixed, and 37 causal observations before the target use $W=6$ local keys. We evaluate the finite-record Bayesian reference on those same records. All matched finite-record spectra use the estimator in Eq.~\eqref{eq:line}, $\alpha=1$, $\gamma=.03$, and 16,384 FFT points. The 37-step spectra are broader instrumentally than the stationary reference.

\begin{table}[!htbp]
\caption{Endpoint spectral affinities under the matched finite-record protocols. Count: DIV .1 vs.\ .9; fixed count: $\lambda=0$ vs.\ 1.}
\label{tab:neural}
\centering\small
\begin{tabular}{lrr}
\toprule
Probe & Count & Fixed count\\
\midrule
Bayesian & .511610 & .572357\\
FactStat & .999874 & .998106\\
Pythia-70M & .999754 & .997204\\
\bottomrule
\end{tabular}
\end{table}
Both frozen neural probes detect statistical separation at fixed nominal count in the tested pool under the paired-swap diagnostic (Holm-adjusted $p=.002,.003$ across four endpoints). Their characteristic peaks shift from .2543 to .2424 for FactStat and .3808 to .3731 rad/token for Pythia (Fig.~\ref{fig:neural}), in the opposite direction from the Bayesian reference. The absolute frequencies and shift directions characterize the distinct response coordinates of each instrument. Across six separation groups, the off-diagonal affinity correlations with the finite Bayesian reference are .925 and .956; these describe relative geometry despite small absolute distances. The nominal-count tests yield $p=.288,.459$, calibrating the instruments' sensitivity to template count. The results concern a single reconstructed pool, checkpoint per model, and symbol mapping, rather than a replication of learning curves.

\begin{figure}[!htbp]
\centering
\includegraphics[width=.96\linewidth]{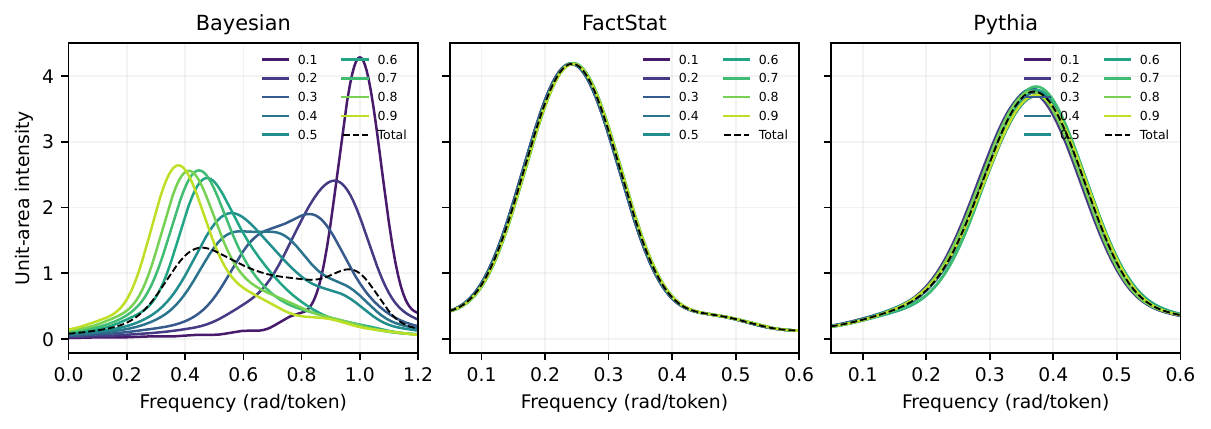}
\caption{Complete count sweep of the matched finite-record reference and frozen neural probes. The finite-record Bayesian posterior receives the fact-conditioned allowed subset; FactStat and Pythia do not. Their local concentration spectra overlap strongly, calibrating the sensitivity of these instruments to nominal context count. Curves are regenerated from the archived numerical spectra.}
\label{fig:neural_count}
\end{figure}
Figure~\ref{fig:neural_count} complements the fixed-count comparison by displaying all nine count conditions. Nearly coincident neural curves are informative measurement boundaries, not evidence of a universal inability of neural probes to detect contextual diversity.

\section{Calibration of specialized text and visual channels}

\label{sec:modal}
\begin{figure}[!htbp]
\centering
\includegraphics[width=.9\textwidth]{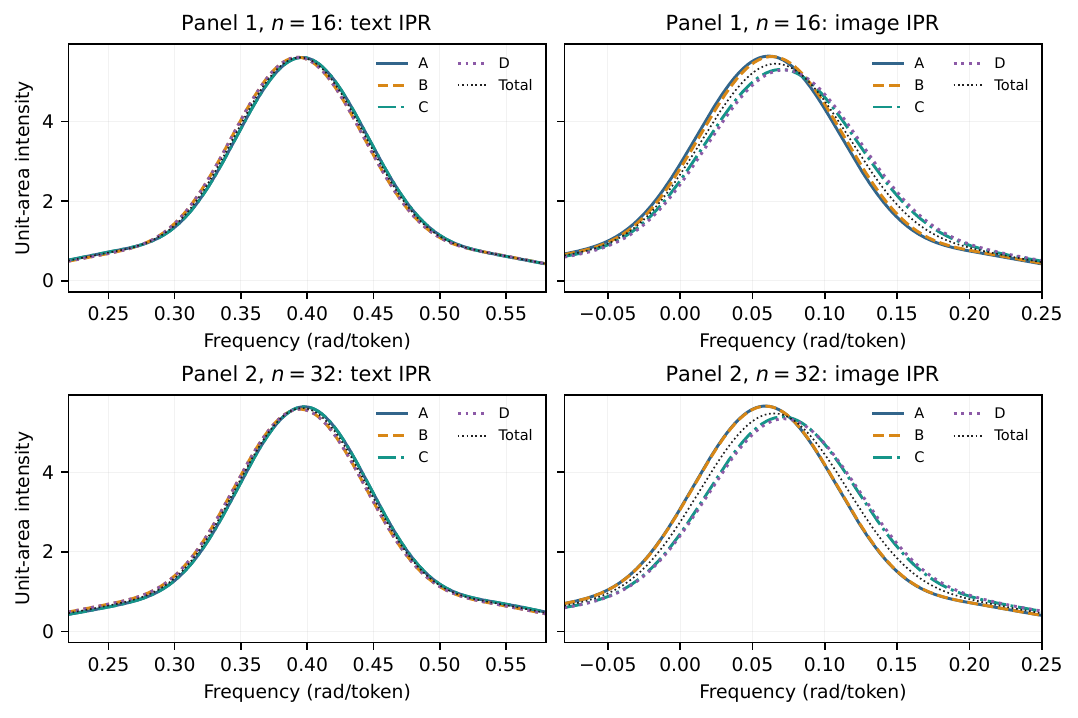}
\caption{Actual neural spectra in two crossed text--image panels. A: low text/low visual; B: high text/low visual; C: low text/high visual; D: high text/high visual. Equal-weight total (black dotted). Text-only A/C and B/D coincide because the inputs are identical. Conditional image concentration exhibits a blueshift and broadening in C/D.}
\label{fig:modal}
\end{figure}
\subsection{Crossed design and probe protocols}
We use the public frozen SmolLM2-360M language model \cite{smollm} and SmolVLM-500M-Instruct \cite{smolvlm}, with 361,821,120 and 507,482,304 parameters respectively. The text-only model sees the text; the multimodal model sees the image and passage. No fine-tuning is performed.

We independently vary text-topic and visual-pattern mixtures in four cells: A (low text/low image), B (high text/low image), C (low text/high image), D (high text/high image). Low mixtures contain one reference family; high mixtures four equally represented families. Text families comprise garden, programming, astronomy and music passages; visual families comprise vertical stripes, horizontal stripes, checker patterns and concentric rings. These constructed collections provide controlled variations of text and image information. Matched images have exactly the same palette and pixel-color counts, changing spatial arrangements. Text is matched across A/C and B/D; images across A/B and C/D.

Panel I contains 16 matched records per cell, with gardening and vertical stripes as references. Panel II contains 32 per cell, with astronomy and horizontal stripes as references, changed names and new image random seeds. Panel II was specified after Panel I, before follow-up inference, and tests the response across two reference choices within the same constructed family design. Appendix~\ref{app:protocols} gives exact protocols.

Each text is truncated to 64 content tokens; the six-key local text IPR supplies 59 observations. For SmolVLM we fix a single 512-by-512 image tile and 64 image tokens. Image-directed mass and conditional image IPR are measured during an identical 59-token teacher-forced descriptive scaffold following the passage. We also measure local text IPR during the multimodal passage. All observables are averaged over heads and layers before phase accumulation. We use $\alpha=1,\gamma=.03$ and 16,384 FFT points.

\subsection{Modality-specific line shapes}
Figure~\ref{fig:modal} illustrates complementary text and visual spectra. The text mixture yields a small redshift in both panels. Exact invariance of the text-only channel to image changes supplies a matched-input control by construction. Conditional image IPR responds to visual variation by a blueshift and broadening. In Panel II at fixed low text the peak shifts from .0591 to .0709 and FWHM increases from .1259 to .1333 rad/token; at fixed high text the peak shifts from .0591 to .0721. Linewidth includes common instrumental broadening.

For each instrument define its mean squared distance for changing one modality while fixing the other:
\begin{align}
 \Delta_{\rm text}&=(H^2_{AB}+H^2_{CD})/2,\\
 \Delta_{\rm image}&=(H^2_{AC}+H^2_{BD})/2.
 \label{eq:sensitivity}
\end{align}
\begin{table}[!htbp]
\caption{Modality sensitivity: $10^3$ times the squared Hellinger distances in Eq.~\eqref{eq:sensitivity}. The same model supports multiple channels. Absolute distances are small.}
\label{tab:modal}
\centering\small
\begin{tabular}{llrr}
\toprule
Panel & Probe channel & Text & Image\\
\midrule
I & SmolLM2 text IPR & .26450 & 0\\
 & SmolVLM image mass & .00379 & .00608\\
 & SmolVLM image IPR & .08934 & 2.24060\\
 & SmolVLM text IPR & 1.58606 & .00224\\
\midrule
II & SmolLM2 text IPR & .40222 & 0\\
 & SmolVLM image mass & .00744 & .07654\\
 & SmolVLM image IPR & .01973 & 4.08846\\
 & SmolVLM text IPR & .07944 & .00045\\
\bottomrule
\end{tabular}
\end{table}
Conditional image IPR exhibits visual-to-text squared-distance ratios of 25.1 and 207.2 in Panels I and II (Table~\ref{tab:modal}). The conditional concentration channel resolves visual variation more strongly than image mass. The multimodal text channel also shows text sensitivity, particularly in Panel I. These measurements illustrate how the selected observable and reference mixture determine sensitivity; the ratios depend on small denominators and are not intrinsic model constants.

\begin{figure}[!htbp]
\centering
\includegraphics[width=.85\textwidth]{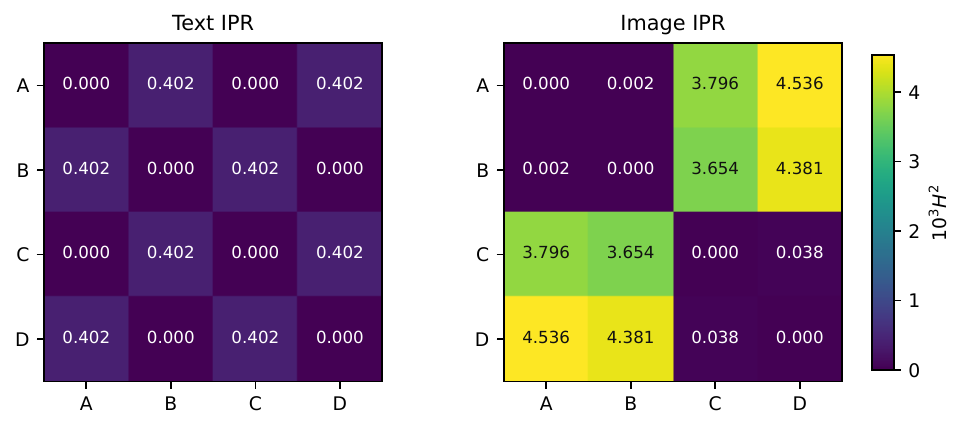}
\caption{Panel II spectral distances ($10^3H^2$) for text IPR and conditional image IPR. A/B and C/D differ in text; A/C and B/D differ in images. Both matrices use a common color scale. The same four datasets have distinct similarity geometries under different probes.}
\label{fig:neural_matrix}
\end{figure}
Figure~\ref{fig:neural_matrix} shows the probe-dependent similarity geometry. The text measurement places A/C and B/D at identical spectral points, whereas image IPR places A/B and C/D close and separates image mixtures.

\paragraph{Conditional inference.}
For each matched contrast we compare the distance between means of record spectra to 1,999 random within-pair swaps (4,096 grid points), conditional on exchangeability of these constructed records. Panel I used text IPR and image mass as primary; the corrected text IPR tests remained above the significance threshold, and the secondary image IPR visual contrasts had unadjusted $p=.080,.088$. Panel II selected image IPR based on the exploratory panel and declared text IPR and image IPR primary before inference. Both intended text contrasts and both intended image contrasts have Holm-adjusted $p=.004$ across eight primary tests. Image IPR also responds to text at the high-image level ($p=.022$), with much smaller distance. The conditional tests establish distinctions in these matched panels, including conservative correction for duplicated text-only contrasts. Further calibration across independent topics, pattern families and checkpoints can extend these measurements to broader contextual structures.

\section{Neural Protocols and Reproducibility}
\label{app:protocols}
\paragraph{Controlled statistical instruments.}
The FactStat implementation is from \url{https://github.com/TinaBehnia/FactStat}, commit \texttt{e2ff441c6b9f81b8ed89f5d741033e5801542a0c}. It uses the relative-position GPTBase architecture, four layers and heads, dimension 32, 203-token vocabulary, training dropout .1, context length 256, and untied embeddings. AdamW uses batch size 64, learning rate .001, betas (.9,.95), weight decay .001, 400 steps and seed 20261204. Training uses 20,000 generated reference records at DIV .5 and validation a separate 200 records. Validation NLL declines from 1.433 at step 100 to 1.096 at step 400. This is a newly trained reference probe, not a published author checkpoint or evidence of factual-learning convergence. Pythia is \texttt{EleutherAI/pythia-70m-deduped}, revision \texttt{e93a9faa9c77e5d09219f6c868bfc7a1bd65593c}, 70,426,624 parameters. A seeded injective symbol-to-single-token mapping is fixed before spectral comparisons. Evaluation uses matched fact identities and nested exposure masks, but sampled sequences are independent across conditions. Source and target occur at positions 3 and 46 (zero-based); queries are 9--45 inclusive. Models operate in FP32 on CPU; attention is measured in evaluation mode. The Bayesian reference is computed in FP64. The $\lambda=1$ condition is identical to DIV .5.

\paragraph{Specialized instruments.}
The public checkpoints are:
\begin{center}
\begin{tabular}{ll}
\toprule
Model & Pinned revision\\
\midrule
\texttt{HuggingFaceTB/SmolLM2-360M} & \texttt{f8027fd0eaeea54caa13c31d31b9fdc459c38b49}\\
\texttt{HuggingFaceTB/SmolVLM-500M-Instruct} & \texttt{753c1752602b5e739af7a7fa6947a635051897a3}\\
\bottomrule
\end{tabular}
\end{center}
They run frozen in BF16 on CPU (PyTorch 2.7.1, Transformers 4.51.3), with 32 language layers and 15 query heads. Eager attention is cast to FP32 for aggregation, and spectral postprocessing is FP64. The first attempt with the default processor produced 17 image tiles; partial visual results were excluded. All reported VLM results use one 512-by-512 tile, resized from the generated 384-by-384 stimulus, and 64 image tokens. The VLM prefix contains 80 tokens including those image tokens, then the 64-token passage, a fixed assistant delimiter, and the 59-token scaffold. The scaffold begins: \emph{I will inspect the image carefully. First I consider the colors and contrast, then the visible patterns, edges and shapes.} Exact scaffold IDs, templates and seeds accompany the numerical artifacts. The image IPR queries follow the passage, whereas text IPR queries occur during the passage.

\begin{figure}[!htbp]
\centering
\includegraphics[width=.7\textwidth]{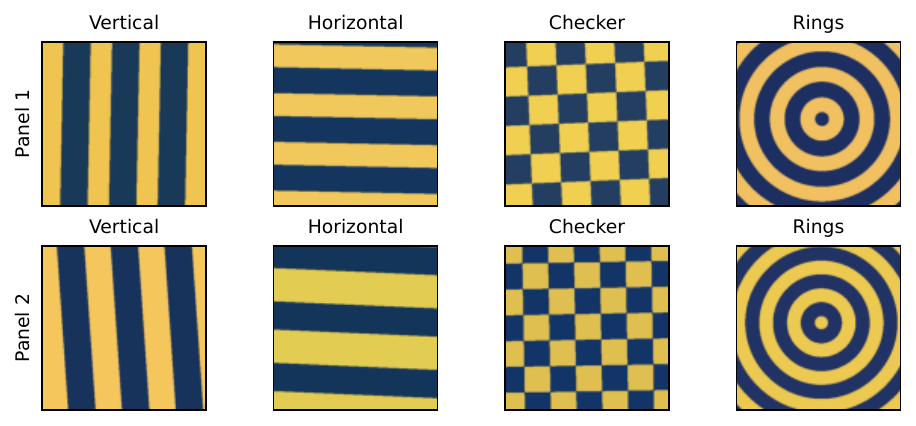}
\caption{Actual examples from the high-image mixtures of each panel. The four spatial patterns share exact palette counts with their corresponding matched low-image stimuli.}
\end{figure}
Image masks are formed by thresholding seeded spatial functions at their median ranks. Exact matched RGB histograms and text-input invariance have been checked. Panel I low images are vertical stripes and low texts garden passages. Panel II uses horizontal stripes and astronomy passages, new names and image seeds. High mixtures contain four equally represented families. Some text templates repeat; sample counts are not independent semantic-topic counts. Panel II shares family definitions and much of the base wording with Panel I.

\paragraph{Paired-swap diagnostic.}
For matched record spectra $k_i,l_i$, the test statistic is $1-\A(\bar k,\bar l)$. Swapping each pair independently leaves $(\bar k+\bar l)/2$ invariant and changes the difference by a signed sum. The code evaluates 1,999 random sign assignments with a plus-one correction. Its conditional interpretation assumes exchangeability under the null. Holm correction is applied to the designated primary endpoints. An exact duplicate text-only spectrum has $p=1$. The table records the principal candidate channels; all 16 contrasts per panel are archived.

\begin{table}[!htbp]
\caption{Multimodal endpoint contrasts. Distance $H^2$ is multiplied by $10^3$; $p$ is unadjusted. Panel I primary: text IPR and image mass. Panel II primary: text IPR and image IPR.}
\centering\small
\setlength{\tabcolsep}{3pt}
\begin{tabular}{llrrrrrrrr}
\toprule
& &\multicolumn{2}{c}{A/B text}&\multicolumn{2}{c}{C/D text}&\multicolumn{2}{c}{A/C image}&\multicolumn{2}{c}{B/D image}\\
Panel & Channel & $10^3H^2$ & $p$ & $10^3H^2$ & $p$ & $10^3H^2$ & $p$ & $10^3H^2$ & $p$\\
\midrule
I & LM text IPR & .2645 & .0140 & .2645 & .0165 & 0 & 1 & 0 & 1\\
 & VLM image mass & .00295 & .0010 & .00464 & .0135 & .00711 & .2415 & .00505 & .2835\\
 & VLM image IPR & .09598 & .0020 & .08270 & .0080 & 2.2491 & .0800 & 2.2321 & .0875\\
II & LM text IPR & .4022 & .0005 & .4022 & .0005 & 0 & 1 & 0 & 1\\
 & VLM image mass & .00162 & .0005 & .01326 & .0005 & .05607 & .0005 & .09701 & .0005\\
 & VLM image IPR & .00171 & .2475 & .03776 & .0055 & 3.7960 & .0005 & 4.3809 & .0005\\
\bottomrule
\end{tabular}
\end{table}
The exploratory layer-block analysis averages image mass over four eight-layer blocks before phase accumulation. Panel II layers 17--24 have mean visual $H^2=2.71\times10^{-4}$, versus $7.65\times10^{-5}$ for all-layer mass; this is not a preselected layer-specific detection test.

\section{Matched Static and Temporal Controls}
\label{app:controls}
\begin{figure}[!htbp]
\centering
\includegraphics[width=.86\textwidth]{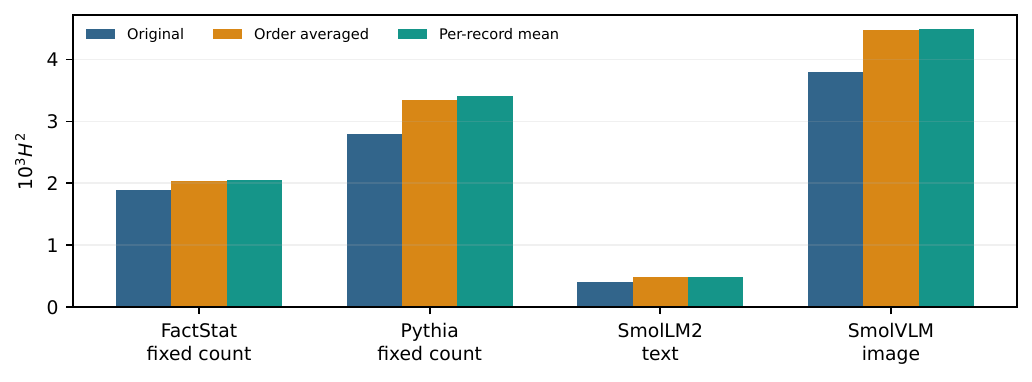}
\caption{Matched temporal controls: original spectra, spectra averaged over within-record order permutations, and spectra from per-record mean values. Fixed-count neural endpoints and Panel II text A/B and visual A/C are shown. The controls quantify the contributions of temporal order and static concentration.}
\label{fig:control}
\end{figure}
From archived descriptor trajectories we regenerate endpoint spectra on 4,096 frequency points in FP64. For order averaging, the code draws independent within-record permutations using RNG seed 27191 and averages 128 resulting spectra. This preserves each scalar multiset exactly. The mean-only control substitutes the per-record mean. We also compute a distance between pooled marginal histograms using 64 fixed bins on $[0,1]$. Histograms have a different measurement resolution, so numerical distance magnitude is not a ranking of testing power.

\begin{table}[!htbp]
\caption{Matched controls. All four distances are $10^3H^2$; histogram distance is between marginal histograms, not spectra. Mean $p$ is from a separate paired-swap mean diagnostic, unadjusted.}
\centering\small
\begin{tabular}{lrrrrr}
\toprule
Contrast & Original & Shuffled & Mean-only & Histogram & Mean $p$\\
\midrule
FactStat count & .126 & .110 & .111 & 2.709 & .179\\
FactStat fixed count & 1.894 & 2.035 & 2.051 & 48.401 & .0005\\
Pythia count & .246 & .294 & .305 & 3.748 & .535\\
Pythia fixed count & 2.796 & 3.353 & 3.407 & 32.492 & .0015\\
Panel I text IPR A/B & .265 & .056 & .048 & 42.544 & .219\\
Panel I image IPR A/C & 2.249 & 2.427 & 2.461 & 45.229 & .093\\
Panel I image IPR B/D & 2.232 & 2.479 & 2.505 & 47.021 & .096\\
Panel II text IPR A/B & .402 & .484 & .484 & 39.254 & .0005\\
Panel II image IPR A/C & 3.796 & 4.477 & 4.493 & 86.320 & .0005\\
Panel II image IPR B/D & 4.381 & 4.987 & 5.007 & 85.666 & .0005\\
\bottomrule
\end{tabular}
\end{table}
The matched controls quantify temporal-order and static-concentration effects within a common spectral space. Per-record means discriminate the principal follow-up contrasts, providing a reference for future objective-specific investigations of dynamical, static, embedding and gradient-based measurements.

\section{Quantifying temporal and static contributions in neural measurements}
\label{sec:controls}

The order sensitivity of Proposition~\ref{prop:order} enables a controlled separation of temporal and static contributions to measured line shapes. We compare the actual attention records with two matched controls. The first independently permutes temporal order within each record, preserving its exact multiset and length; we average spectra over 128 such shuffles. The second substitutes each record's mean for all its values, preserving between-record mean variation but removing fluctuations. Both use the identical spectral transform, broadening and distance. A separate 64-bin marginal histogram comparison appears in Appendix~\ref{app:controls}.

Figure~\ref{fig:control} in Appendix~\ref{app:controls} visualizes the matched comparisons. For FactStat fixed-count endpoints, original, order-averaged and mean-only squared distances (times $10^3$) are 1.894, 2.035, 2.051; for Pythia they are 2.796, 3.353, 3.407. In Panel II the corresponding text distances are .402, .484, .484 and image A/C distances 3.796, 4.477, 4.493. These measurements establish that static concentration already carries substantial information for the principal contrasts. The exploratory Panel I text A/B distance, by contrast, decreases from .265 to .056 after order averaging (the original contrast was exploratory, with a corrected endpoint test above the significance threshold). ADCS thus quantifies the contributions of static and ordered attention information, providing complementary measurements of the contextual response. The matched controls show when static information accounts for the observed distinctions.

The analytical conditional-IID controls in Section~\ref{sec:freqcontrols} independently quantify static and temporal contributions in the stationary reference. Together, these analyses connect the stationary and finite-record formulations while distinguishing phase-response spectra from connected fluctuation spectra.

\clearpage

\section{Four-probe protocols and supplementary spectral results}

\subsection{Measurement design and common instruments}
\label{sec:adcs_protocol}
The expanded characterization study comprises 41 controlled conditions and 1,248 record occurrences (Table~\ref{tab:adcs_design}). For the full FactStat benchmark we generate the three structures MC1Pos10, MC10Pos1 and MC10Pos10 with nine DIV values each using the official generator \cite{factcode} at commit \texttt{e2ff441c6b9f81b8ed89f5d741033e5801542a0c}. These fresh controlled reconstructions implement the published generator design using newly specified seeds. For each of two generator pools (seeds 20261205 and 20261206) we retain 16 matched fact identities per condition, keep the Markov laws and position templates fixed across each DIV sweep, and enforce the exact eligible template counts. Each record has 50 symbolic input tokens and provides 45 query observations (positions 5--49, zero based). The fixed-count sweep uses 32 preselected rows from each of the six archived matched separation conditions, with the earlier 37-query protocol. The two text--image panels use the identical previously generated text and images (16 and 32 records per cell); earlier SmolLM2 and SmolVLM trajectories are reused for the exact same inputs. This expanded matched measurement study combines new observations with the explicitly identified shared calibration records.

For each condition we measure four primary instruments with the same spectral construction. The Bayesian instrument uses a fixed common bank of all 30 eligible structure--template labels within each of the two pools and a uniform prior. It evaluates the causal likelihood of the observed prefix, including the positions or absence of factual symbols and the Markov likelihood of generic symbols, then uses posterior inverse participation ratio (IPR). The bank is held fixed across all 27 conditions; the actual structure, DIV and exposure mask are not provided. For the separate fixed-count sweep, the fixed reference is the ten original Markov laws at $\lambda=1$, evaluated on a six-generic-symbol window; it is not refit as $\lambda$ changes. Structure-specific and fact-conditioned Bayesian responses are retained as additional calibration channels. The generator-informed bank defines a calibrated statistical instrument with explicit reference laws.

The three neural instruments are frozen Pythia-70M-deduped \cite{pythia}, SmolLM2-360M \cite{smollm} and SmolVLM-500M-Instruct \cite{smolvlm}. The symbolic records use the same 203-word injective mapping, with each word represented by one token in all three tokenizers. All receive identical mapped symbol strings; SmolVLM operates in language-only mode. A fixed six-key causal attention window, renormalized within each head, yields IPR averaged over heads and layers. The additional frozen FactStat checkpoint from the earlier study measures the 33 symbolic conditions. All neural measurements use the pinned checkpoints and unchanged parameters; new inference ran on CPU with BF16 for pretrained models where supported.

On the text--image panels the Bayesian instrument has separately calibrated text and visual channels. The text channel uses a uniform four-family prior and a smoothed unigram likelihood on the last six SmolLM2 tokens. The calibration uses the known template wording rendered with new names, not the evaluated group labels or weights. The image channel uses a uniform four-family prior, a diagonal Gaussian approximation to five spatial patch features calibrated on 96 images per family with independent phase seeds, and an $8\times8$ raster of 48-pixel patches. Mean log likelihoods over six patches yield posterior trajectories. Both channels use the normalized four-mode IPR $(\sum_j a_j^2-1/4)/(3/4)$. The image patch index is a spatial observation coordinate, not a language token index. The primary Bayesian multimodal spectrum is the equal mixture of its two normalized channel spectra. The primary SmolVLM multimodal spectrum similarly combines its text IPR and conditional image IPR channel spectra with equal weights; the channels are separately retained. This operation combines measurements, not temporal trajectories on a joint physical axis. The language-only Pythia and SmolLM2 probes measure the text input (first 64 native content tokens, 59 causal observations) and do not observe image changes. The SmolVLM text and visual observation protocols are as in the preceding calibration.

All finite-record responses use $\alpha=1$, $\gamma=.03$, normalized line shapes and a 16,384-point Fourier grid. For the four primary instruments we compute 164 group spectra, 24 equal-group-weight total spectra, peak positions, FWHM, total and leave-one-out affinities, pairwise affinity matrices and effective diversity. The four-probe distances use Eq.~\eqref{eq:adcs_distance} with equal instrument weights. Within each study the observation protocol is held fixed. Record lengths, calibration banks, and modality protocols differ across study families; we do not interpret their absolute frequencies as a single globally calibrated physical scale.

\paragraph{Conditional statistical diagnostics.}
For each of 48 endpoint and modality contrasts the statistic is squared Hellinger distance between the two averages of record spectra, calculated on 4,096 grid points. We use 1,999 random within-pair swaps and a plus-one correction, with Holm adjustment across all 48. The three structural comparisons after averaging over nine DIV levels are exploratory: the matched unit is a fact within a generator pool and all its DIV records are averaged before pairing. Holm correction for these 12 probe--structure contrasts is separate. Tests are conditional on the matched records, fixed pools and exchangeability under the null; they do not sample independent natural corpora or independently retrained models. Split-half differences provide a reference for sampling variation, not a significance threshold. The Bayesian calibration and the neural readouts select information coordinates, so the resulting effect sizes are not comparable as absolute physical sensitivities without further calibration.

\subsection{Complete spectral and endpoint diagnostics}

\begin{table}[!htbp]
\centering\small
\caption{Effective number of groups in each probe-specific response space under equal group weights. The measured effective number describes the resolution of these scalar observables, not the number of semantic topics.}
\label{tab:adcs_effective}
\begin{tabular}{lrrrr}
\toprule
Study & Bayes & Pythia & SmolLM2 & SmolVLM\\
\midrule
MC1Pos10 & 1.008412 & 1.000044 & 1.000115 & 1.003072\\
MC10Pos1 & 1.007094 & 1.000169 & 1.000368 & 1.001491\\
MC10Pos10 & 1.006812 & 1.000143 & 1.000249 & 1.002225\\
Fixed-count & 1.023339 & 1.000948 & 1.000549 & 1.002762\\
Panel I & 1.003653 & 1.000429 & 1.000265 & 1.001695\\
Panel II & 1.000606 & 1.000101 & 1.000402 & 1.001787\\
\bottomrule
\end{tabular}
\end{table}

\begin{figure}[!htbp]
\centering
\includegraphics[width=.98\textwidth]{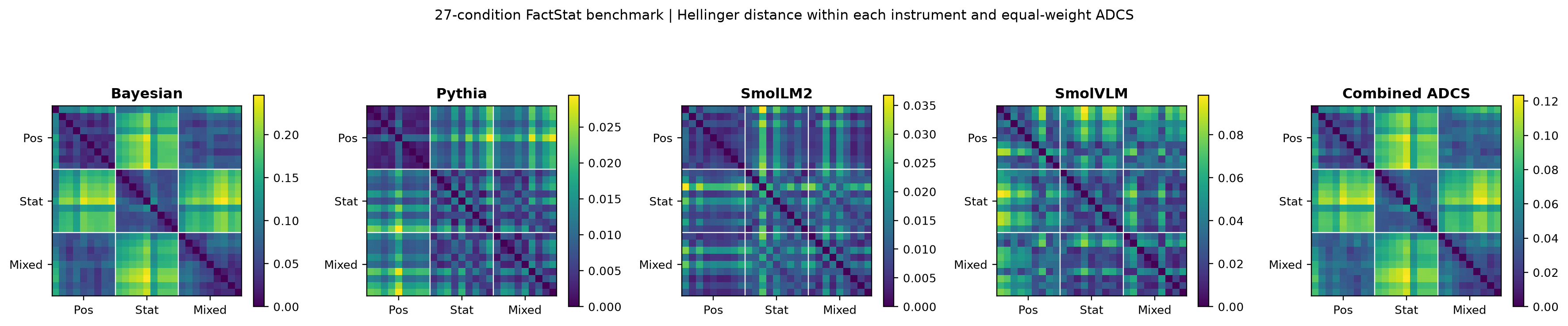}
\caption{Pairwise Hellinger distances for all 27 FactStat conditions, arranged by structure and DIV. Each probe-specific color scale is labeled. The final matrix is the equal-weight four-probe distance.}
\label{fig:adcs_27}
\end{figure}

\begin{figure}[!htbp]
\centering
\includegraphics[width=.98\textwidth]{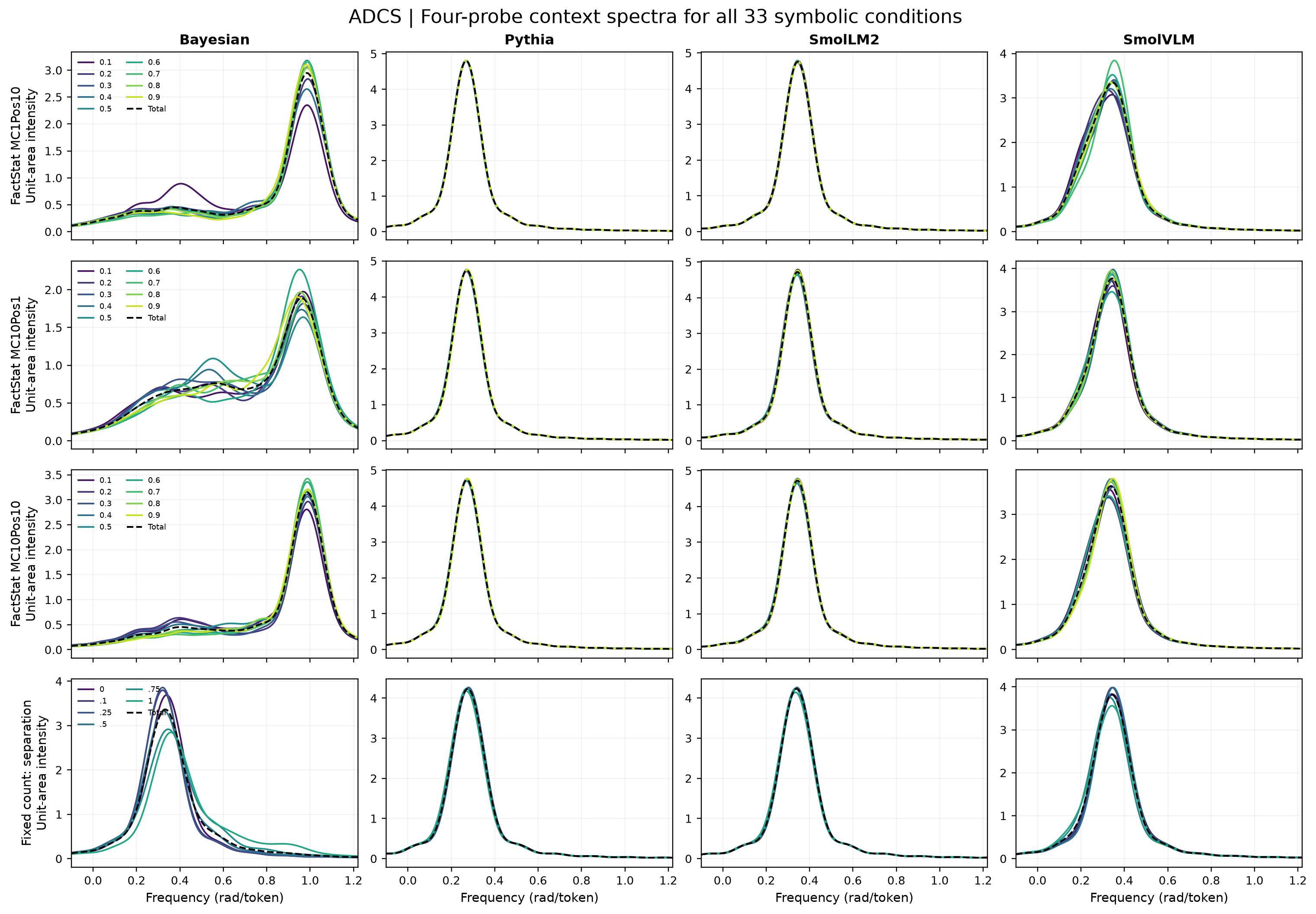}
\caption{Group and total spectra for all 33 symbolic conditions under the four primary instruments. Rows are positional, statistical, mixed and fixed-count separation. Spectra are computed from archived measured trajectories or calibrated Bayesian likelihoods.}
\label{fig:adcs_symbolic}
\end{figure}

\begin{figure}[!htbp]
\centering
\includegraphics[width=.98\textwidth]{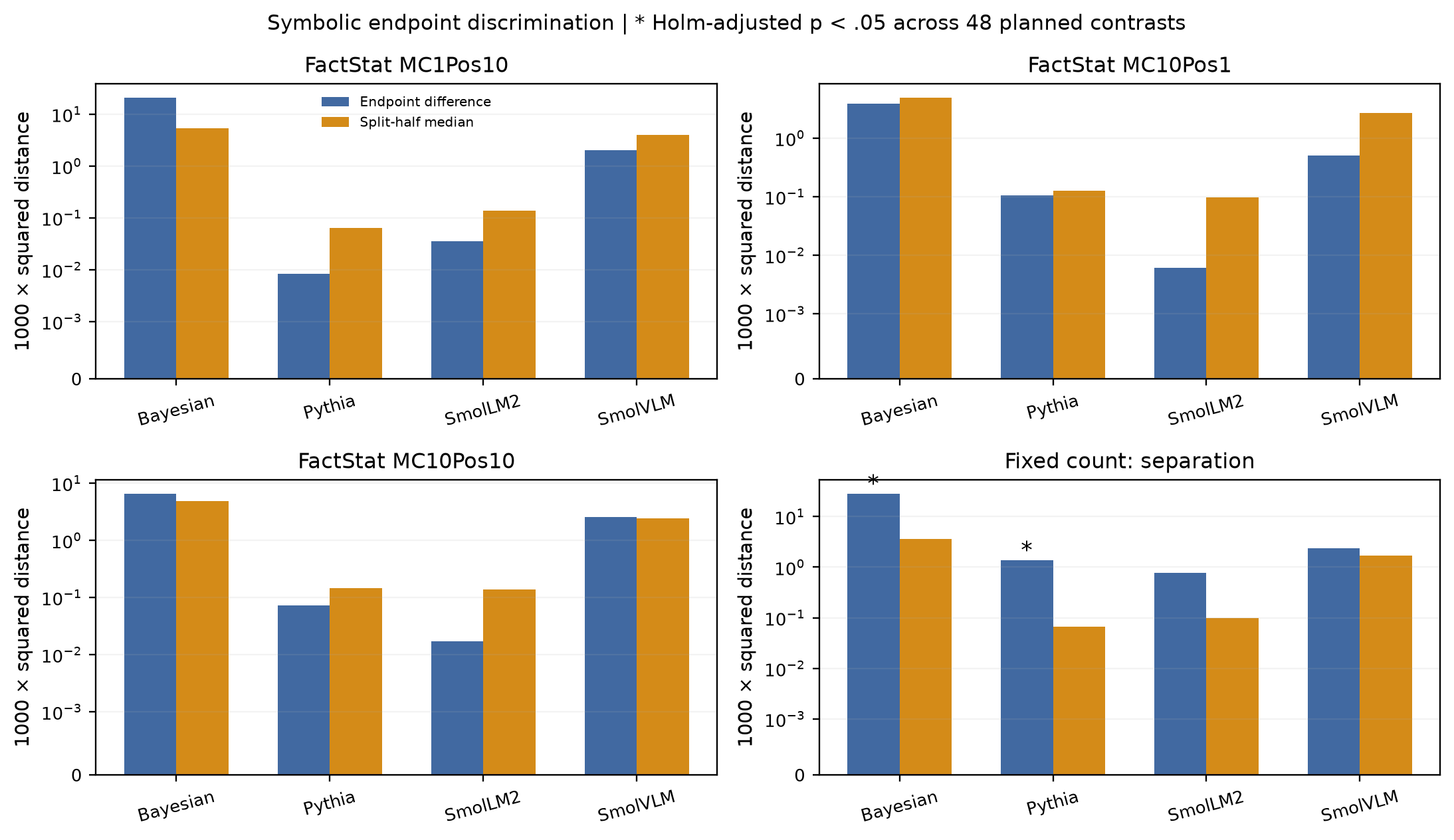}
\caption{Endpoint spectral distance versus the within-condition split-half reference. Asterisks indicate Holm-adjusted $p<.05$ in the 48-test family.}
\label{fig:adcs_endpoint}
\end{figure}

\begin{figure}[!htbp]
\centering
\includegraphics[width=.98\textwidth]{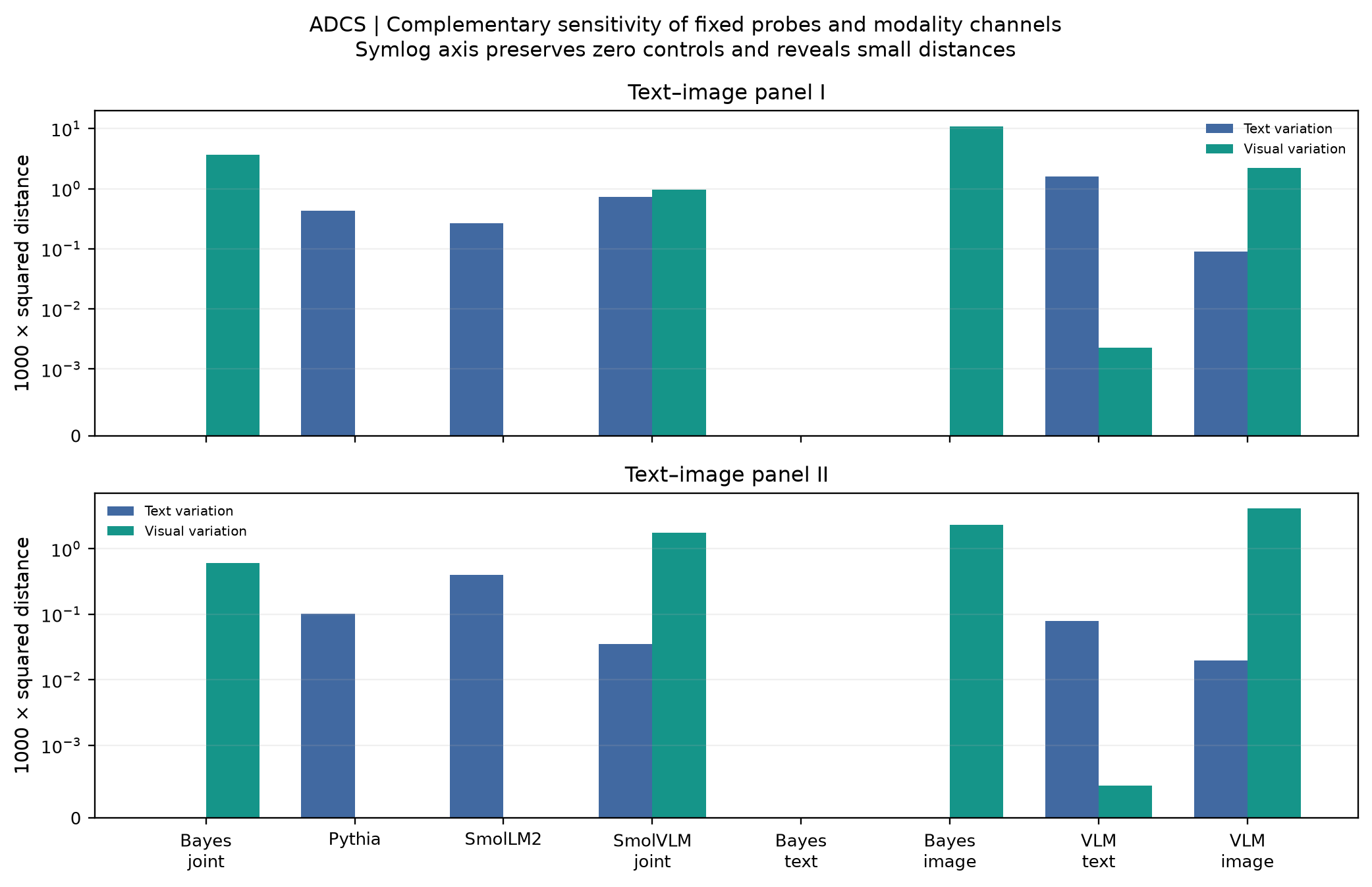}
\caption{Mean text and image squared spectral distances for each instrument and the separate Bayesian and SmolVLM channels. Zero text-only visual distances are matched-input controls.}
\label{fig:adcs_sensitivity}
\end{figure}

\clearpage

\section{Within-structure spectral geometry across the four probes}
\label{app:div_matrices}
\begin{figure}[!htbp]
\centering
\includegraphics[width=.84\textwidth]{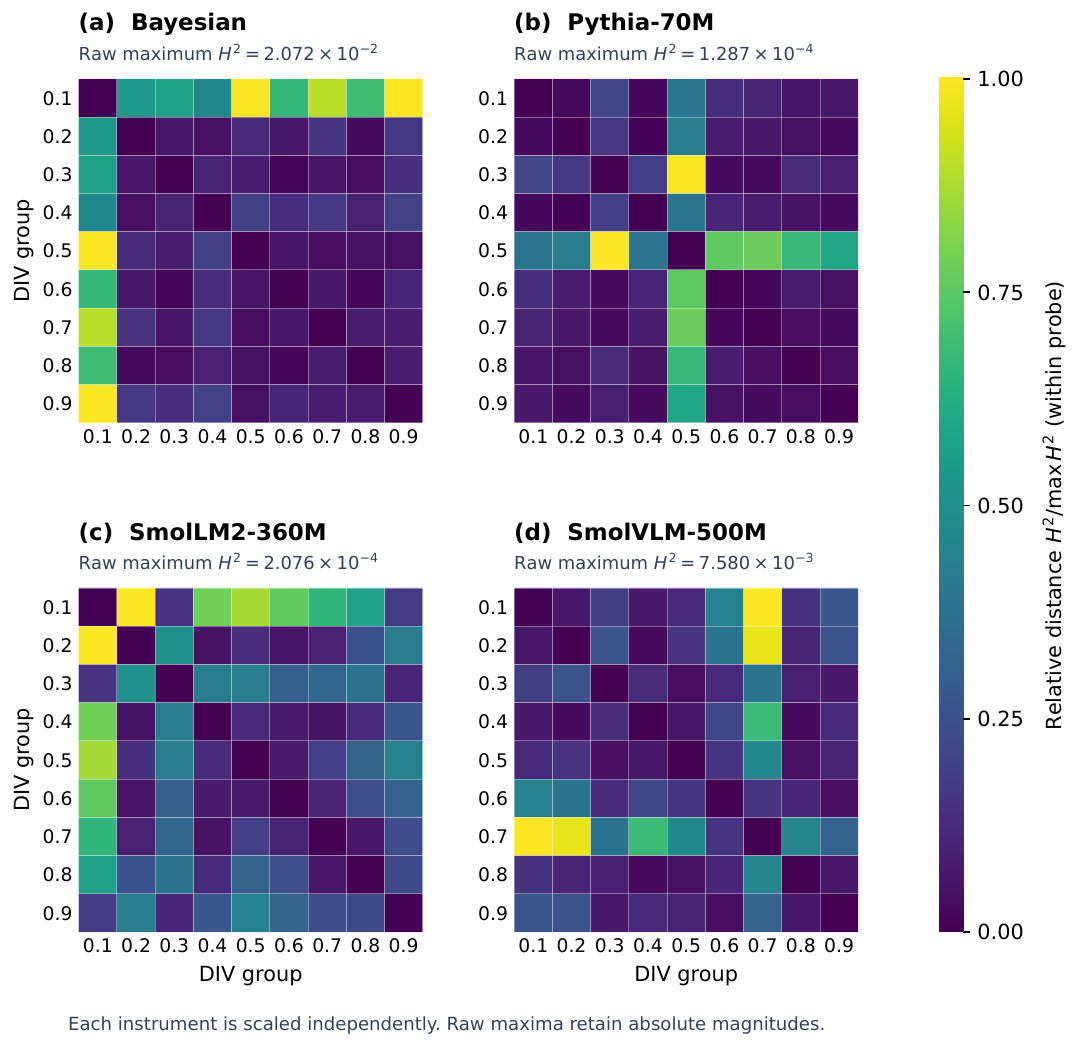}
\caption{Relative pairwise spectral distances for MC1Pos10 positional contexts. Panels (a)--(d) correspond to Bayesian, Pythia, SmolLM2 and SmolVLM. Each panel has its own unit-maximum normalization and labeled raw maximum.}
\label{fig:div_position}
\end{figure}

\begin{figure}[!htbp]
\centering
\includegraphics[width=.84\textwidth]{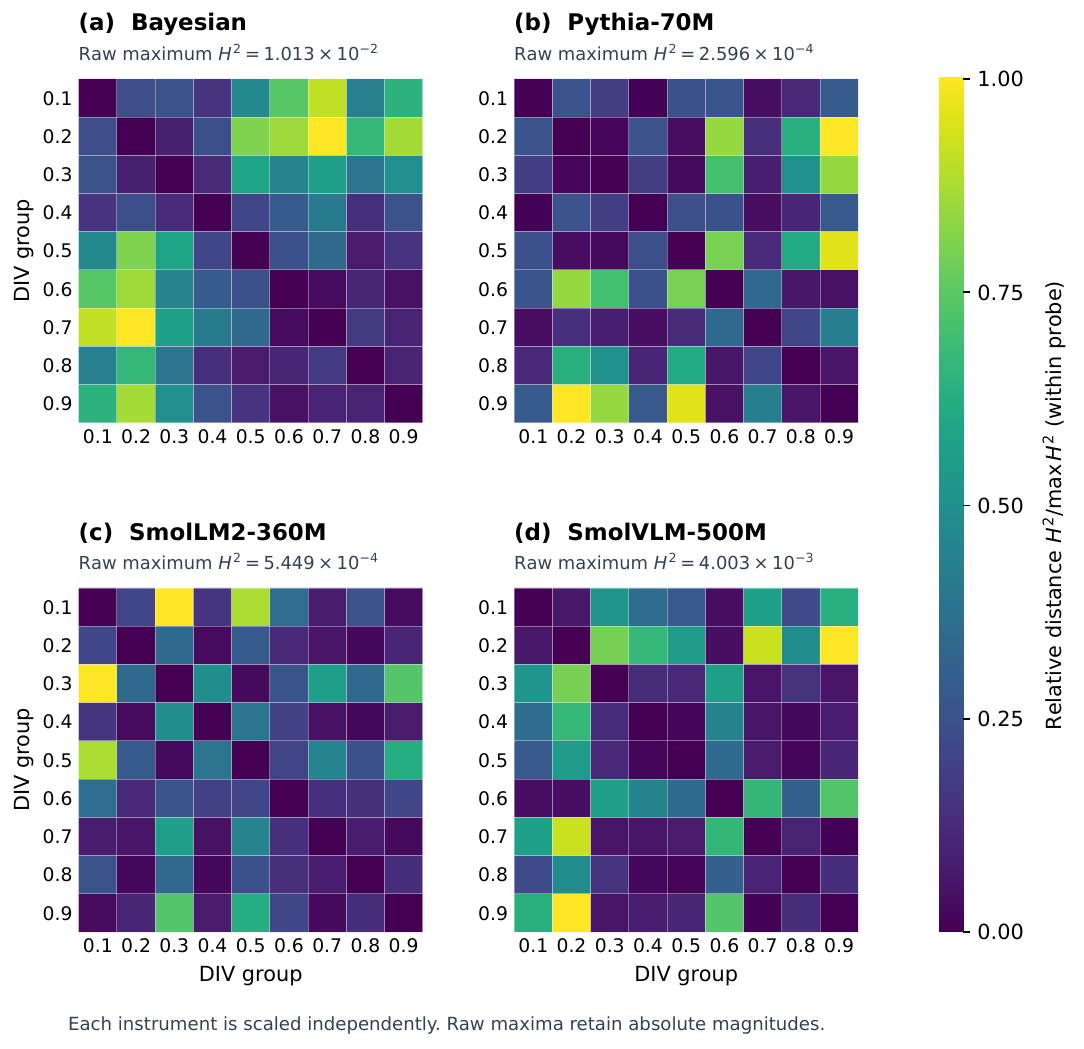}
\caption{Relative pairwise spectral distances for MC10Pos10 mixed contexts, with the same probe-specific normalization convention as Fig.~\ref{fig:div_position}.}
\label{fig:div_mixed}
\end{figure}

Figures~\ref{fig:div_position} and \ref{fig:div_mixed} extend the independently normalized visualization to the positional and mixed FactStat contexts. Each probe is measured on the same records within a condition; display normalization gives each matrix its own unit maximum. The raw maxima identify the distance scale, and Table~\ref{tab:div_pair_means} retains the original mean distances across the 36 distinct pairs in each structure.

\subsection{Statistical-only context characteristics}

\paragraph{Bayesian: statistical and positional contextual identification.}
The statistical-only panel attains its largest distance at DIV .5/.6 ($H^2=.014592$), and its closest pair is .8/.9 ($H^2=.0008282$). This geometry describes the distinguishability of the prefix-dependent posterior concentration dynamics under the common generator-informed reference bank. The prominent separation of the two intermediate groups illustrates how a spectral measurement can organize contexts according to their statistical response rather than their nominal exposure count. The earlier stationary, fact-conditioned calibration in Fig.~\ref{fig:matrix} supplies a complementary measurement with its own conditioning and resolution.

\paragraph{Pythia: model-dependent local contextual concentration.}
The farthest measured groups are DIV .3/.9 ($H^2=.0003864$), while .4/.8 have the closest spectra ($H^2=1.72\times10^{-6}$). The pattern quantifies the way the frozen Pythia attention readout relates the symbolic records along the causal coordinate. Its separation at fixed nominal count in the controlled transition-law sweep provides an additional, directly identified statistical characteristic of this instrument. The raw mean and maximum also establish the relatively compact response geometry of the selected local observable on the nominal-count sweep.

\paragraph{SmolLM2: complementary organization of contextual relationships.}
DIV .1/.3 is the farthest pair ($H^2=8.05\times10^{-4}$), while .1/.9 is the closest ($H^2=6.12\times10^{-6}$). This contrast illustrates that the contextual response measured by a frozen language model has a different organization from the numerical ordering of exposure counts. A direct comparison strengthens the interpretation: the Bayesian distances for .1/.3 and .1/.9 are .002283 and .003890, respectively, whereas the SmolLM2 distances reverse that ordering. Positive panel rescaling preserves the ordering, so the measured relative geometries differ by more than a uniform change of sensitivity. The crossed text--image experiment further characterizes SmolLM2's response to controlled text variation.

\paragraph{SmolVLM: language-context response and modality-specific channels.}
Its statistical-only language readout yields a farthest pair of .1/.4 ($H^2=.002968$) and a closest pair of .5/.9 ($H^2=8.26\times10^{-5}$). The measured mean distance is .000838, the largest among the three local neural readouts in this sweep. This is a characteristic of the selected language-attention response; the symbolic input is common to the three neural probes. The separate conditional image-attention measurement in the multimodal experiment supplies the controlled visual characteristic. Considering these channels together demonstrates how ADCS can characterize different information dimensions through a model's selected observables.

Across the four instruments the mean squared distances over the 36 distinct pairs are $.003974$ (Bayesian), $.0000953$ (Pythia), $.000207$ (SmolLM2) and $.000838$ (SmolVLM). These scales complement the independently normalized geometries. The observed extrema and the ordering reversal are descriptive properties of the measured matrices, with conditional statistical inference supplied by the matched tests in the next subsection. The full within-structure extrema and raw means in Appendix~\ref{app:div_matrices} extend this characterization to positional and mixed contexts.

\paragraph{Positional characteristics.}
In MC1Pos10, variation in the eligible positional templates changes the contextual organization of the records. The Bayesian response places DIV .1 at relatively large distances from the other groups, with its maximum at .1/.5 ($H^2=.02072$). The neural measurements provide different local-attention response patterns: the most separated pairs are .3/.5 (Pythia), .1/.2 (SmolLM2), and .1/.7 (SmolVLM). The mean SmolVLM distance is .001726, compared with .00002475 and .00006445 for Pythia and SmolLM2. These are measurements of the contextual responses to the constructed positional variation, with the neural channels retaining the same six-key concentration observable.

\paragraph{Mixed characteristics.}
In MC10Pos10, the combined statistical and positional context structure yields another family of response geometries. The Bayesian maximum occurs at .2/.7, and its closest pair is .6/.7. The Pythia and SmolVLM maxima occur at .2/.9; their closest pairs are .1/.4 and .7/.9, respectively. SmolLM2's maximum occurs at .1/.3, the same pair as in the statistical-only sweep, while its closest pair becomes .2/.8. These similarities and differences provide a descriptive fingerprint of the selected probe responses under the mixed context protocol.

\paragraph{Cross-structure information characteristics.}
Under the common instrument protocols, the Bayesian and SmolVLM mean distances are largest within the positional family, while Pythia and SmolLM2 have their largest mean distances within the statistical-only family. The differences between the three constructed structures thus produce different response scales as well as different relative relationships. These descriptive statistics characterize the recorded group spectra; the separately reported paired tests supply inferential calibration for the designated contrasts. Table~\ref{tab:div_extrema} records the closest and farthest measured group pairs and their raw squared distances. Together the within-probe geometries and unscaled magnitudes supply quantitative coordinates for subsequent observable-aligned characterization of contextual information.

\begin{table}[!htbp]
\centering\small
\caption{Mean of the 36 distinct pairwise squared Hellinger distances ($10^3 H^2$) for each FactStat structure and instrument. Values use the original, unscaled distance.}
\label{tab:div_pair_means}
\begin{tabular}{lrrrr}
\toprule
Structure & Bayesian & Pythia & SmolLM2 & SmolVLM\\
\midrule
MC1Pos10 & 4.72106 & 0.02475 & 0.06445 & 1.72582\\
MC10Pos1 & 3.97393 & 0.09527 & 0.20719 & 0.83778\\
MC10Pos10 & 3.81689 & 0.08023 & 0.14002 & 1.25048\\
\bottomrule
\end{tabular}
\end{table}

\begin{table}[!htbp]
\centering\small
\setlength{\tabcolsep}{4pt}
\caption{Descriptive extrema of the 36 off-diagonal pair distances for every structure and instrument. The pair labels are nominal DIV values, and the numerical columns give the original squared Hellinger distances multiplied by $10^3$. These extrema summarize measured relative geometry.}
\label{tab:div_extrema}
\begin{tabular}{llrrrr}
\toprule
Structure & Probe & Closest pair & $10^3H^2$ & Farthest pair & $10^3H^2$\\
\midrule
MC1Pos10 & Bayesian & 0.3/0.6 & 0.26840 & 0.1/0.5 & 20.72294\\
 & Pythia & 0.2/0.4 & 0.00089 & 0.3/0.5 & 0.12866\\
 & SmolLM2 & 0.2/0.4 & 0.01019 & 0.1/0.2 & 0.20759\\
 & SmolVLM & 0.4/0.8 & 0.20745 & 0.1/0.7 & 7.58005\\
\midrule
MC10Pos1 & Bayesian & 0.8/0.9 & 0.82821 & 0.5/0.6 & 14.59186\\
 & Pythia & 0.4/0.8 & 0.00172 & 0.3/0.9 & 0.38639\\
 & SmolLM2 & 0.1/0.9 & 0.00612 & 0.1/0.3 & 0.80546\\
 & SmolVLM & 0.5/0.9 & 0.08265 & 0.1/0.4 & 2.96776\\
\midrule
MC10Pos10 & Bayesian & 0.6/0.7 & 0.30835 & 0.2/0.7 & 10.13086\\
 & Pythia & 0.1/0.4 & 0.00155 & 0.2/0.9 & 0.25958\\
 & SmolLM2 & 0.2/0.8 & 0.01166 & 0.1/0.3 & 0.54494\\
 & SmolVLM & 0.7/0.9 & 0.02366 & 0.2/0.9 & 4.00311\\
\bottomrule
\end{tabular}
\end{table}


\clearpage

\section{Retrospective comparison with published learning outcomes}\label{app:learning}

The three structures differ in whether statistical laws, positions or both vary. We use only published factual accuracy in Figure 3, which requires the correct target to be the only distinct factual token in the completion. We extracted 162 approximate plotted three-run means by vector digitization: three structures, nine diversity levels, three checkpoints (3k, 4k and 16k), and ID/OOD evaluation. These values are not original per-run observations.

\subsection{Exploratory alignment hypothesis}
An increased number of contexts can reduce the association between fact identity and nuisance context. If a fact is assigned uniformly to $m$ out of $N$ identifiable templates and the marginal template prior is uniform, the fact--template mutual information is $\log(N/m)$. More generally the contextual coupling is $\E_f D_{\rm KL}(P(C\mid f)\Vert P(C))$, which depends on the exposure law and observed descriptor. In the testbed the source token already suffices to determine the ideal factual target; generalization failures concern learning and using the correct representation, not the logical nonexistence of sufficient information.

The measured reduction in ideal-concentration overlap as template count increases provides a spectral coordinate whose ordering agrees with the reported early factual-learning slowdown in the statistical structure. At the same time, decreasing fact--context dependence can support transfer across held-out contexts. These complementary observations motivate a quantitative investigation of the relationship between contextual information and learning rates. The ideal-concentration reference measures the specified statistical observable; a learned factual-response spectrum and its relation to training rate are subjects for subsequent validation. Neural optimization additionally depends on the model, parameterization and objective; related work on task--model alignment in kernel spectral learning \cite{kernel} concerns a different operator. The present context line shapes are Fourier response spectra of a dataset-side process, not spectra of neural tangent kernels, gradients or the unembedding operator.

\subsection{Comparison and matched controls}
\begin{figure}[!htbp]
 \centering
 \includegraphics[width=.86\linewidth]{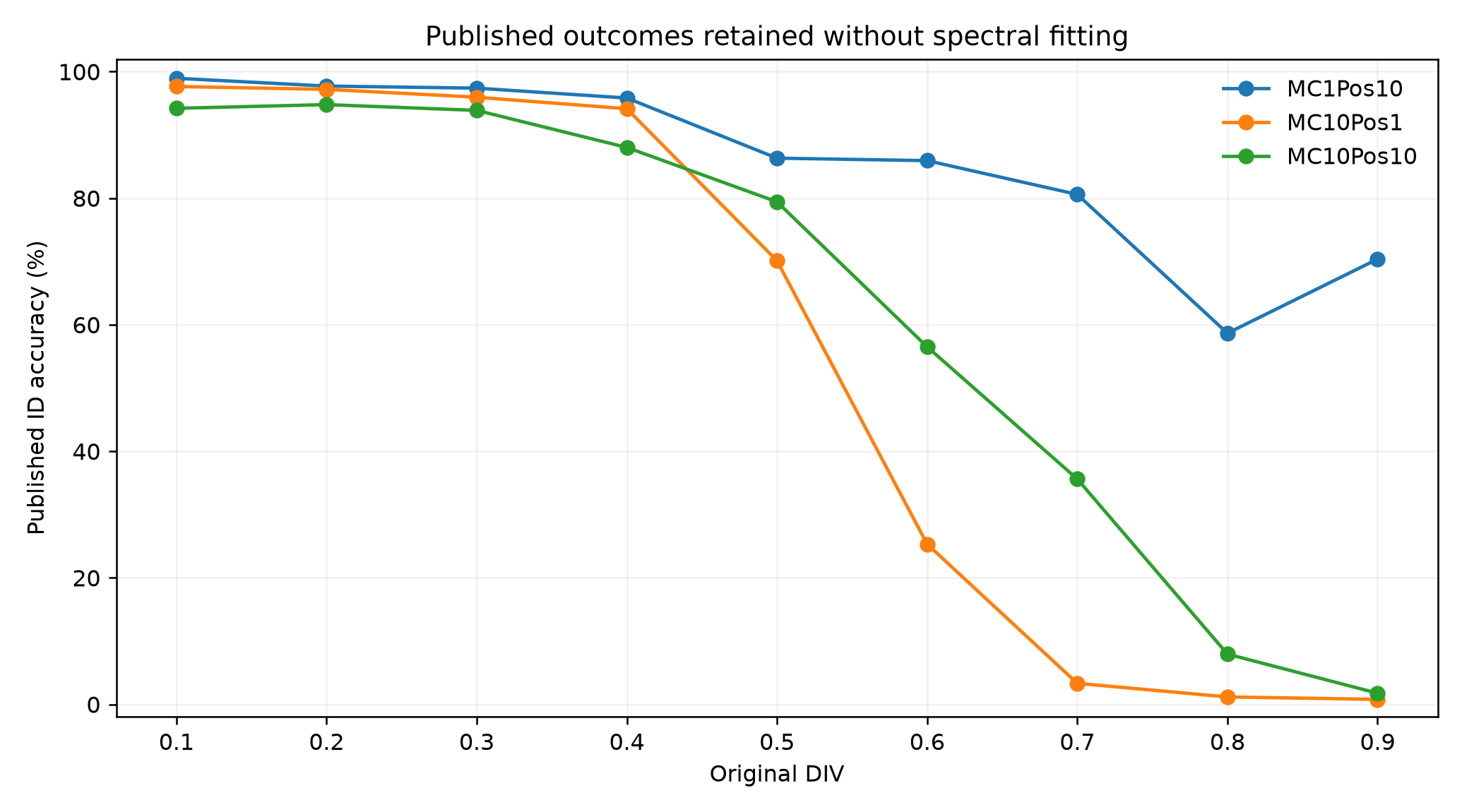}
 \caption{Approximate published factual-accuracy means at 3k steps (source Figure 3, vector-digitized) for the positional, statistical and mixed structures. At the same nominal DIV, context structure strongly affects early learning.}
 \label{fig:accuracy}
\end{figure}
For MC10POS1, ideal-reference affinity and early ID accuracy have Spearman rank correlations of 1.000 (3k) and 0.967 (4k). The nominal count coordinate $-\mathrm{DIV}$ gives exactly the same rank ordering, while the 16k OOD rank correlation with affinity is zero. The comparison therefore identifies an early-learning association and establishes the need for matched controls before assigning incremental predictive or causal significance.

A retrospective regression compares $\operatorname{logit}(\widehat y)=b_0+b_t\log(s/3000)+b_d z$, fitted by least squares in predicted accuracy, where $s$ is the training checkpoint and $z$ is a scalar coordinate. We fit separate ID and OOD curves, using either odd $m$ and testing on even $m$, fitting 3k/4k and testing on 16k, or leaving one context structure out. Three matched scalar models use $z=\log m$, $z=1-A_{\rm stat}$, or $z=(m-1)\mathbf1_{\rm stat}$ (nominal statistical variation). The generic spectral affinity for positional-only is one; for mixed and statistical-only it shares the reconstructed statistical projection. The final baseline explicitly knows whether statistical variation is present.

\begin{table}[!htbp]
 \centering\small
 \caption{Retrospective mean absolute accuracy error (percentage points) across related published conditions. Smaller is better. Structure denotes mean leave-one-structure-out error. Each model has three fitted coefficients.}
 \label{tab:validation}
 \begin{tabular}{llrrr}
 \toprule
 Evaluation & Coordinate & Held-out DIV & 16k & Structure\\
 \midrule
 ID & Pooled nominal $\log m$ &9.72&1.26&13.27\\
 ID & Generic spectral affinity &5.94&0.58&7.70\\
 ID & Nominal statistical variation &5.40&0.95&7.38\\
 \midrule
 OOD & Pooled nominal $\log m$ &22.06&7.15&26.91\\
 OOD & Generic spectral affinity &16.73&9.41&20.65\\
 OOD & Nominal statistical variation &11.92&8.36&17.18\\
 \bottomrule
 \end{tabular}
\end{table}
Table~\ref{tab:validation} demonstrates that the generic spectral coordinate improves on pooled nominal diversity in several retrospective comparisons. The structure-aware count provides a strong matched reference, with comparable or lower errors in several evaluations. Additional logarithmic and collision-focus controls support this calibration. The one-dimensional joint-context projection has limited resolution when positional information identifies the template. Together these results motivate observable-specific measurements and matched comparisons for investigating learning behavior.

In additional matched regressions, mean static concentration and the conditional IID spectral affinity provide held-out-DIV ID/OOD errors of 5.76/15.06 and 5.93/17.62 percentage points, respectively, compared with 5.94/16.73 for the original spectral affinity. These matched diagnostics quantify the predictive contributions of static concentration and independent-response references. Their comparative errors calibrate the information already present in static observables and motivate objective-specific investigations of temporal information.

The authors' intervention experiments \cite{facts} implicate optimization of the unembedding layer in the high-diversity factual-learning slowdown. This finding identifies an important target for future learning-aligned spectroscopy: data-side contextual spectra can be compared with measurements of the unembedding dynamics and controlled optimization interventions.


\clearpage

\begin{thebibliography}{99}
\small
\setlength{\itemsep}{1pt}
\setlength{\parsep}{0pt}
\setlength{\parskip}{0pt}
\bibitem{facts} T. Behnia, P. Deora, and C. Thrampoulidis.
Facts in Stats: Impacts of Pretraining Diversity on Language Model Generalization.
\emph{Proceedings of the 43rd International Conference on Machine Learning}, PMLR \textbf{306}, 7314--7341 (2026).
\url{https://proceedings.mlr.press/v306/behnia26a.html}.
\bibitem{oal} F. Li.
Observable-Aligned Learning: Estimation Under Distributional and Dynamical Constraints.
\emph{arXiv:2612.05448v1} (2026). \url{https://arxiv.org/abs/2612.05448}.
\bibitem{kubo} R. Kubo.
A stochastic theory of line shape. \emph{Advances in Chemical Physics} \textbf{15}, 101--127 (1969).
\href{https://doi.org/10.1002/9780470143605.ch6}{doi:10.1002/9780470143605.ch6}.
\bibitem{blume} M. Blume.
Stochastic theory of line shape: generalization of the Kubo--Anderson model.
\emph{Physical Review} \textbf{174}, 351 (1968).
\href{https://doi.org/10.1103/PhysRev.174.351}{doi:10.1103/PhysRev.174.351}.
\bibitem{diversity} T. Leinster and C. A. Cobbold.
Measuring diversity: the importance of species similarity.
\emph{Ecology} \textbf{93}, 477--489 (2012).
\href{https://doi.org/10.1890/10-2402.1}{doi:10.1890/10-2402.1}.
\bibitem{factcode} T. Behnia et al. FactStat public research code.
\url{https://github.com/TinaBehnia/FactStat}. Accessed 4 December 2026.
\bibitem{kernel} A. Canatar, B. Bordelon, and C. Pehlevan.
Spectral bias and task-model alignment explain generalization in kernel regression and infinitely wide neural networks.
\emph{Nature Communications} \textbf{12}, 2914 (2021).
\href{https://doi.org/10.1038/s41467-021-23103-1}{doi:10.1038/s41467-021-23103-1}.
\bibitem{attention} S. Jain and B. C. Wallace.
Attention is not explanation. \emph{Proceedings of NAACL-HLT}, 3543--3556 (2019).
\href{https://doi.org/10.18653/v1/N19-1357}{doi:10.18653/v1/N19-1357}.
\bibitem{gordon} A. Gordon, G. Baker, G. Wang, W. Snell, S. Van Wingerden, and D. Murfet.
Towards Spectroscopy: Susceptibility Clusters in Language Models.
\emph{Proceedings of the 43rd International Conference on Machine Learning}, PMLR \textbf{306}, 36247--36314 (2026).
\url{https://proceedings.mlr.press/v306/gordon26a.html}.
\bibitem{doremi} S. M. Xie, H. Pham, X. Dong, N. Du, H. Liu, Y. Lu, P. Liang, Q. V. Le, T. Ma, and A. W. Yu.
DoReMi: Optimizing Data Mixtures Speeds Up Language Model Pretraining.
\emph{Advances in Neural Information Processing Systems} \textbf{36} (2023).
\url{https://arxiv.org/abs/2305.10429}.
\bibitem{zhu} W. Zhu, L. Shi, K. Wei, Z. Wang, Y. Zhou, and H. Zhang.
Rethinking Convergence in MoE Training: The Role of Routing Sparsity.
\emph{Proceedings of the 43rd International Conference on Machine Learning}, PMLR \textbf{306}, 167666--167688 (2026).
\url{https://proceedings.mlr.press/v306/zhu26ao.html}.
\bibitem{lasy} I. Lasy, N. Y. Cai, and K. Ayonrinde.
RouterInterp: Understanding Superposed Specialisation in Mixture of Experts Routing.
\emph{Proceedings of the 43rd International Conference on Machine Learning}, PMLR \textbf{306}, 62858--62883 (2026).
\url{https://proceedings.mlr.press/v306/lasy26a.html}.

\bibitem{vendi} D. Friedman and A. B. Dieng. The Vendi Score: A Diversity Evaluation Metric for Machine Learning. \emph{Transactions on Machine Learning Research} (2023). \url{https://arxiv.org/abs/2210.02410}.
\bibitem{wang} P. Wang, Y. Shen, Z. Guo, M. Stallone, Y. Kim, P. Golland, and R. Panda. Diversity Measurement and Subset Selection for Instruction Tuning Datasets. \emph{arXiv:2402.02318} (2024). \url{https://arxiv.org/abs/2402.02318}.
\bibitem{yang} Y. Yang et al. Measuring Data Diversity for Instruction Tuning: A Systematic Analysis and A Reliable Metric. \emph{arXiv:2502.17184} (2025). \url{https://arxiv.org/abs/2502.17184}.
\bibitem{pythia} S. Biderman et al. Pythia: A Suite for Analyzing Large Language Models Across Training and Scaling. \emph{Proceedings of the 40th International Conference on Machine Learning}, PMLR \textbf{202}, 2397--2430 (2023). \url{https://proceedings.mlr.press/v202/biderman23a.html}.
\bibitem{smollm} L. Ben Allal et al. SmolLM2: When Smol Goes Big -- Data-Centric Training of a Small Language Model. \emph{arXiv:2502.02737} (2025). \url{https://arxiv.org/abs/2502.02737}.
\bibitem{smolvlm} A. Marafioti et al. SmolVLM: Redefining Small and Efficient Multimodal Models. \emph{arXiv:2504.05299} (2025). \url{https://arxiv.org/abs/2504.05299}.
\bibitem{han} S. Han, Y. Cao, K. Yu, and L. Chen. Revealing Long-context Potential of Attention Heads via Frequency Kernels. \emph{Proceedings of the 43rd International Conference on Machine Learning}, PMLR \textbf{306}, 39644--39654 (2026). \url{https://proceedings.mlr.press/v306/han26e.html}.

\end{thebibliography}
\end{document}